\documentclass[acmtog, nonacm=true]{acmart}

\usepackage{xspace}
\usepackage{amsmath}
\usepackage{xcolor}
\usepackage{color}
\usepackage{multirow}
\usepackage{rotating}
\usepackage{gensymb}
\usepackage{wrapfig}
\usepackage{soul}
\usepackage{siunitx}
\usepackage{caption}
\usepackage{mathtools}
\usepackage{subcaption}
\usepackage{overpic}
\usepackage{cleveref}
\usepackage{circledtext}
\circledtextset{charf=\Large}
\ExplSyntaxOn
\cs_if_exist:NT \draw_set_linewidth:n
  { \cs_if_exist:NF \draw_linewidth:n { \cs_gset_eq:NN \draw_linewidth:n \draw_set_linewidth:n } }
\cs_if_exist:NT \draw_set_dash_pattern:nn
  { \cs_if_exist:NF \draw_dash_pattern:nn { \cs_gset_eq:NN \draw_dash_pattern:nn \draw_set_dash_pattern:nn } }
\ExplSyntaxOff
\newcommand{\name}{{\textit{TopTree}\xspace}}

\setcopyright{none}

\begin{document}

\makeatletter
\let\@authorsaddresses\@empty
\makeatother
\citestyle{acmauthoryear}

\title[\name]%
      {\name: Generating 3D Tree Models from Aerial Images}

\author{Sarker Miraz Mahfuz}
\authornote{Both authors contributed equally to this research.}
\affiliation{%
\institution{Kiel University}
\city{Kiel}
\country{Germany}
}

\author{Niklas C. Koser}
\authornotemark[1]
\affiliation{%
\institution{Kiel University}
\city{Kiel}
\country{Germany}
}

\author{Xiaochen Zhou}
\affiliation{%
\institution{Zoom Inc.}
\city{San Jose}
\country{USA}
}

\author{Yulong Dai}
\affiliation{%
\institution{Purdue University}
\city{West Lafayette}
\country{USA}
}

\author{Dominik L. Michels}
\affiliation{%
\institution{KAUST}
\city{Thuwal}
\country{Saudi Arabia}
}

\author{Wojtek Pa{\l}ubicki}
\affiliation{%
\institution{Adam Mickiewicz University}
\city{Pozna\'{n}}
\country{Poland}
}

\author{Bedrich Benes}
\affiliation{%
\institution{Purdue University}
\city{West Lafayette}
\country{USA}
}

\author{S\"oren Pirk}
\affiliation{%
\institution{Kiel University}
\city{Kiel}
\country{Germany}
}

\renewcommand{\shortauthors}{Sarker Miraz et al.}
\settopmatter{printacmref=false}

\begin{abstract}
We present \name, a method for the approximate 3D reconstruction of trees from a single top-down RGB image of urban and forest scenes. Reconstructing trees from top-down images is difficult and ill-posed because the upper canopy occludes the trunk and main branches, which existing methods first attempt to detect. \name\ first segments individual trees, estimates metric depth and species labels, and back-projects each visible canopy into a point cloud. Conditioned on this point cloud and the predicted species, a graph-generative neural network generates a plausible 3D skeletal branching structure, which is converted into branch geometry and completed with procedurally generated foliage. We show that our method generates complex 3D tree models of various species, and we validate \name\ using established point-cloud and image-space metrics. Complex tree models of up to 6,000 nodes can be generated in 5.4 seconds, while we can achieve an average scene IoU of 0.61.

\end{abstract}

\begin{teaserfigure}
 \includegraphics[width=\textwidth]{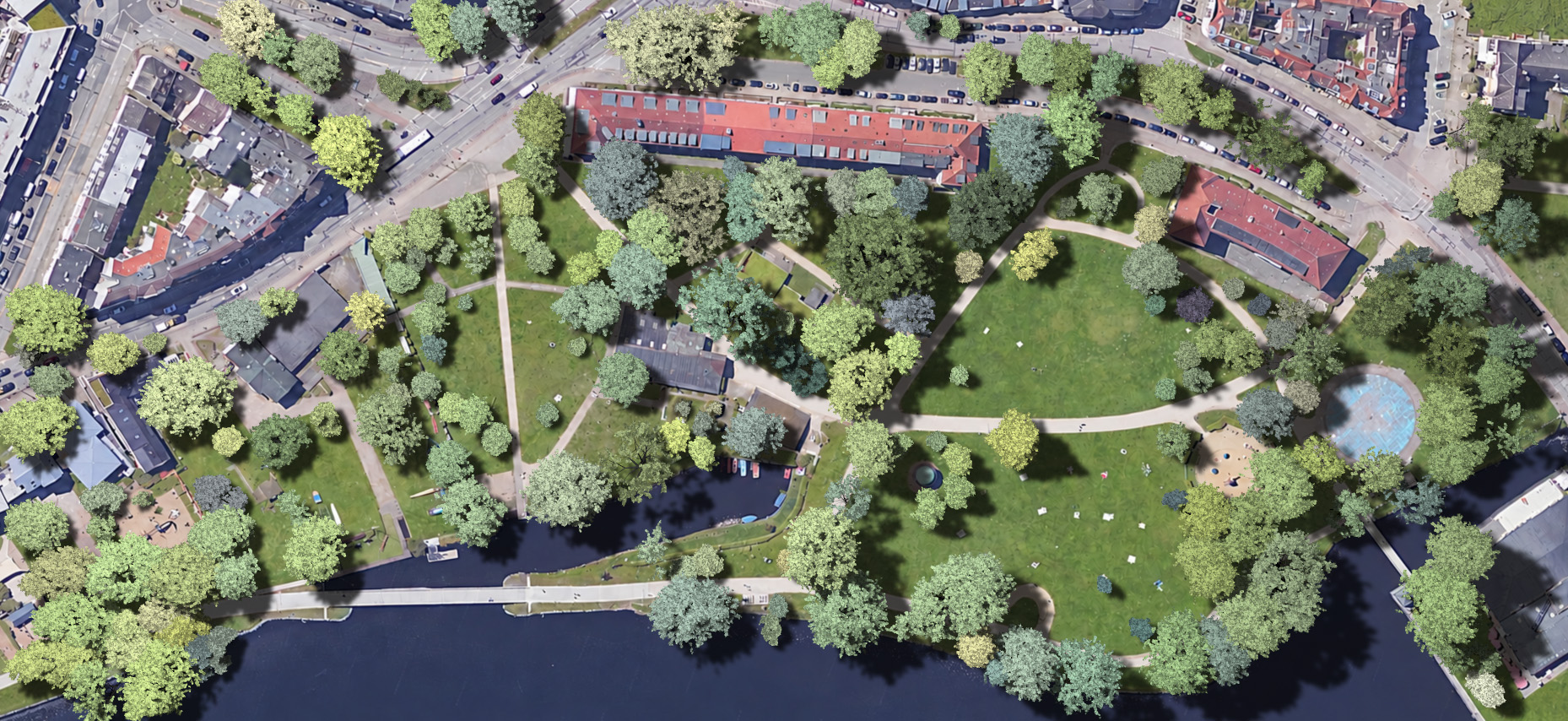}
  \caption{Given a top-down aerial image, our method approximately reconstructs complex 3D tree models for individual instances of trees. From an RGB input image, we first predict depth and instance masks. The instance masks are used to stencil the depth image, which -- in turn -- allows us to compute point clouds of individual trees. We then use the point clouds to generate skeletal graphs that fit their shape. This allows us to produce 3D tree models with high visual fidelity to approximately reconstruct forest and urban scenes.}
  \label{fig:teaser}
\Description{Aerial image of a park and the 3D tree models reconstructed from it.}
\end{teaserfigure}

\maketitle

\section{Introduction}
Trees are complex 3D structures whose geometry can be captured through developmental (procedural) models or by reconstructing real-world data. Application domains such as ecology, urban forestry, and smart farming require models with high visual fidelity and benefit from detailed 3D tree models for downstream tasks such as estimating carbon sequestration~\cite{TANG2024103903} and biomass~\cite{FAN2022109211}. For 3D reconstruction, key factors include the input data (point clouds, images, or videos) and how it was captured. An intuitive, and probably most common, approach is to use human perspective. Data is often captured from ground level, and most 3D reconstruction algorithms also operate with this assumption. While this allows reliable recognition of the trunk and main branches, sensing ground-level data at scale requires tedious navigation across complex natural and urban terrain. The recent proliferation of UAVs has significantly changed this perspective. Users can fly over the canopy much faster, and large datasets can be captured very quickly. Moreover, contrary to satellite imagery, UAVs provide much greater detail.

Many existing methods for reconstructing trees focus on ground-level sensor data~\cite{Li:2021:SingleImageReconstruction,10.1145/1964921.1964948}. A common strategy is to separate the reconstruction of the main branching structure from that of the tree crown. Existing approaches employ user-defined sketches~\cite{Tan:2008:SIT:1409060.1409061}, extract tree contours~\cite{Firoze23CVPR}, or perform image segmentation~\cite{Argudo:2016:SRR:2949067.2949098} to compute envelopes that are subsequently populated with branch and leaf geometry~\cite{10.5555/2331067.2331083}. Other methods leverage sets of images~\cite{NeubertTreeParticle07} or point clouds~\cite{Xu07,Liu2021ToG}, including data-driven approaches to tree reconstruction~\cite{Liu2021ToG}, AdTree~\cite{rs11182074} and DiffTS~\cite{marks2025iccv}. Existing ground-based methods have shown great success in reconstructing trees from LiDAR data with high visual accuracy. However, such methods remain limited by the quality and coverage of the captured point clouds and often struggle in scenes containing multiple or complex trees. However, 3D vegetation reconstruction from UAVs remains largely under-addressed, and only a handful of methods attempt to fully reconstruct trees from top-views~\cite{grammatikaki2026treeon,grammatikaki-2026-treesformer}.

Reconstructing a complete tree from a single top-down observation is a fundamentally ill-posed problem. From a top-down viewpoint, large portions of the tree, including the trunk, inner branching structure, and occluded lower branches, are only weakly constrained by the image or not observable at all. Even with accurate instance segmentation and depth estimation, multiple geometrically and biologically plausible branching configurations can explain the same canopy silhouette and depth profile, precluding the recovery of a unique tree geometry. Nevertheless, the global shape of a tree crown is not arbitrary. Its top-down silhouette contains strong cues about the underlying self-organizing growth of the dominant branching structure. The extent of the canopy, the distribution of foliage clusters, and the overall distribution of canopy mass reflect long-term competition for light and space and therefore provide indirect evidence about the organization of the branches supporting the crown. In contrast, younger branches, twigs, and leaves are governed by more local and variable growth processes that produce less stable silhouette patterns. Our key observation is to decompose approximate tree reconstruction into two complementary components: a learned generative model produces the dominant skeletal branching structure, while procedural modeling generates the finer branch and foliage geometry.

We analyze top-down RGB images using computer vision foundation models to detect individual tree crowns with \textit{Segment Anything} (SAM3)~\cite{carion2025sam3} and estimate scene depth with \textit{Depth Pro}~\cite{bochkovskiy2025depth}. Together with estimated camera intrinsics, the resulting instance masks and depth map allow us to back-project the visible surface of each tree into an individual top-down point cloud. We treat this point cloud as a weak geometric condition rather than as a direct observation of the tree's complete structure. A graph-generative neural network then predicts a three-dimensional skeletal graph whose global branching structure is plausible and consistent with the observed canopy geometry.

Our graph-generative model \name\ consists of two stages. First, a variational autoencoder learns a compact continuous representation of skeletal tree graphs. We convert each skeleton into an endpoint graph and serialize its nodes in a
deterministic order, with each node represented by its three-dimensional endpoint position, radius, and parent relation. The autoencoder maps this sequence to a fixed-size latent representation while retaining the information required to reconstruct both graph topology and branch geometry. Second, a conditional flow-matching model based on a Diffusion Transformer generates these latent representations conditioned on the top-down point cloud and the tree species. The model then decodes the latent representation into a complete three-dimensional skeletal graph. This formulation lets the model represent the input's inherent ambiguity: rather than recovering an unobservable ground-truth skeleton, it generates a plausible branching structure from a learned distribution conditioned on the visible canopy.

Our experiments show that existing foundation models can reliably produce tree-instance masks and depth estimates across a range of drone footage, satellite, and synthetically rendered top-down scenes. We train the graph-generative model on paired skeletal graphs and top-down point clouds obtained from trees generated using a state-of-the-art procedural model~\cite{Li:2021:SingleImageReconstruction}. The resulting pipeline generates complex tree models from top-down images of forests and urban landscapes. Each detected tree is processed independently, and the generated models are arranged using positions estimated from their instance masks to reconstruct the complete scene. Fig.~\ref{fig:teaser} shows the reconstruction of a scene containing 209 tree models from a single image in 842 seconds.

In summary, our contributions are: (1)~a pipeline for extracting per-tree geometric observations from top-down RGB images using foundation models for instance segmentation and monocular depth estimation; (2)~a compact, topology-preserving continuous representation of skeletal tree graphs that supports variational encoding and flow-based generation; and (3)~\name, a conditional graph-generative model that samples plausible three-dimensional skeletal branching structures from top-down point clouds and specified tree species and integrates them with procedural geometry generation to reconstruct complete tree models at scale.

\section{Related Work}\label{sec:rw}
Given the importance of vegetation in many applications, modeling trees and plants has been a focus of computer graphics research for many years. Early methods for modeling trees focused on their fractal properties \cite{Oppenheimer:86,Smith:SIGG84} and structural repetitiveness \cite{10.1145/218380.218427}. Methods based on particle systems \cite{Aono:CGaA:84} represent early efforts to incorporate environmental responsiveness. L-systems, inspired by linear cell subdivision \cite{LINDENMAYER1968300}, are a foundational method for modeling vegetation \cite{Pwp90BOOK}. Later methods focus on environmental responsiveness \cite{10.1145/237170.237279} and expanded the modeling capabilities of L-Systems, however, they resemble complex programming languages, requiring advanced skills and iterative refinement despite visualization tools \cite{Karwowski2004TheLP}. Biologically inspired approaches, such as those proposed by \citet{dereffye1988}, focus on plant competition and self-organization of plants~\cite{10.1145/1531326.1531364}, with models estimating environmental effects through tree geometry~\cite{CGF:CGF12282}. Recent advances introduced complex dynamic effects like obstacle interaction~\cite{Hadrich:2017:IMA:3128975.3128982}, wind~\cite{Pirk:2014:WTC:2661229.2661252,7836345}, fire~\cite{Pirk:2017:IWC:3130800.3130814}, growth~\cite{Pirk:2012:CAM:2366145.2366188} and root modeling \cite{10.1145/3592145}.
Even more recently, researchers have focused on modeling trees with neural networks by either directly predicting the branching structure of trees~\cite{10.1109/TVCG.2023.3307887}, by mapping language to parameters of procedural models~\cite{zuffi_eccv2024_awol}, by directly learning L-Systems~\cite{10.1145/3394105,10.1145/3627101}, or through neural ranking~\cite{10950450}.

As sensor data, such as point clouds and images, become more readily available, researchers have also focused on reconstructing vegetation. Existing methods allow reconstructing branching structures and foliage from images~\cite{10.1145/1141911.1141929,Tan:2008:SIT:1409060.1409061,Drettakis04, Bradley:2013:IRS:2461912.2461952}, by leveraging segmentation masks~\cite{Argudo:2016:SRR:2949067.2949098}, or by computing foliage density~\cite{NeubertTreeParticle07}. It has also been recognized that neural networks provide a powerful means of extracting semantic information from images, which can then guide the generation of tree models using 3D proxy shapes~\cite{Li:2021:SingleImageReconstruction}.
Besides focusing on images, several methods aim at reconstructing trees from point clouds~\cite{Xu07,Liu2021ToG,10.1145/1964921.1964948}. \citet{10.1145/2508363.2508368} even leverage sequences of point clouds to capture the dynamics of the growth of plants. AdTree~\cite{rs11182074} is the state-of-the-art method for modeling trees from aerial point clouds. However, while point clouds provide the intriguing advantage of providing structural cues that cannot be easily obtained from images, they are more challenging to capture. Furthermore, airborne-captured point clouds are limited by the resolution of points representing trees.

Recent learning-based methods reconstruct branching structures from observations in which foliage or the acquisition viewpoint occludes parts of the tree. SVDTree takes a masked image of a tree from a frontal or oblique view. It predicts a three-dimensional voxel grid that distinguishes trunk, branches, and foliage and uses this grid to construct one complete tree model~\cite{li2024svdtree}. TreeFormer receives an image of a visible branching structure, such as a root or grapevine, and predicts the positions and connections of its skeleton in the image plane. During training, a minimum spanning tree constrains the predicted graph to remain connected and free of cycles~\cite{liu2025treeformer}. For point cloud input, Smart-Tree estimates the direction and distance from each observed point to the center of its branch before tracing the skeletal structure~\cite{dobbs2023smart}. C{\'a}rdenas et al. group points from aerial scans and connect the resulting branch components with a minimum spanning tree~\cite{cardenas2022reconstruction}. Marks et al. use a diffusion model to predict node positions and branch directions. Both methods construct the final topology with a minimum spanning tree~\cite{marks2025iccv}.

\begin{figure*}[t]
\centering
\includegraphics[width=1\textwidth]{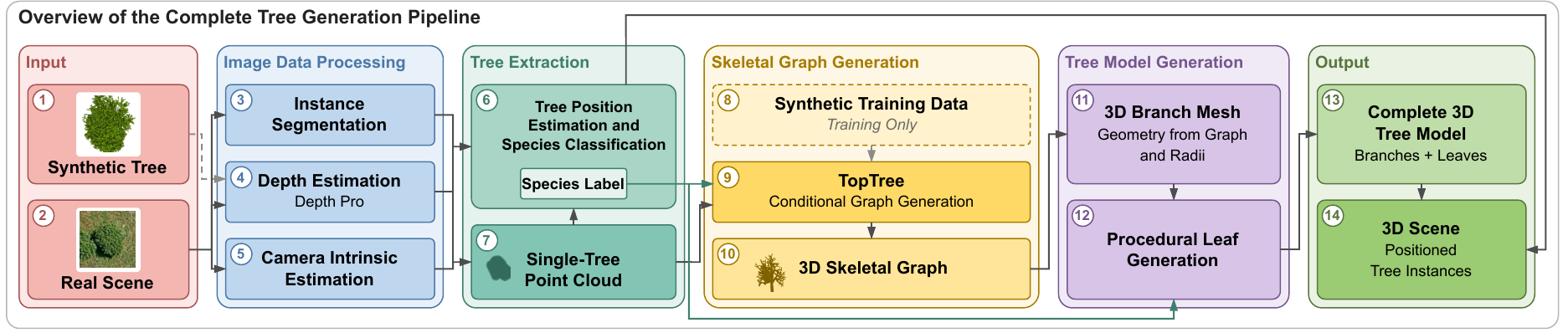}
\caption{Overview of the tree generation pipeline. From a top-down image of a real scene~\circledtext{2}, we compute instance segmentation masks~\circledtext{3}, a dense depth map~\circledtext{4}, and the camera intrinsics~\circledtext{5}, and obtain a point cloud for each tree~\circledtext{7}. We then estimate the position of a tree and classify its species from the point cloud~\circledtext{6}. Conditioned on the point cloud and species, \name~\circledtext{9} generates the tree's skeletal branching structure~\circledtext{10}, which is converted into a 3D surface mesh~\circledtext{11} and completed with procedural foliage~\circledtext{12} into a 3D tree model~\circledtext{13}. The instance masks provide the tree positions~\circledtext{6} for arranging the trees in a forest scene~\circledtext{14}. The graph-generative model is trained on synthetic data from procedurally generated trees~\circledtext{8}, whose renderings~\circledtext{1} pass through the same depth estimation and point cloud extraction, so that training and inference see point clouds produced in the same way (dashed, training only).
}
\label{fig:overview}
\Description{Diagram of the pipeline from a top-down image to complete 3D tree models.}
\end{figure*}

Recent progress in 3D generative modeling has focused on producing meshes that are directly usable in graphics pipelines, moving beyond implicit fields that require post-hoc meshing. Early transformer-based approaches such as PolyGen~\cite{10.5555/3524938.3525607} model meshes autoregressively by sequentially predicting vertices and faces, demonstrating that discrete sequence models can capture mesh structure while representing ambiguity via sampling. More recently, large-vocabulary, token-based mesh generators have substantially improved mesh compactness and topology quality. MeshGPT~\cite{169c010193e94b6a9e6b161a6bb3957b} learns a quantized mesh vocabulary and uses a decoder-only transformer to autoregressively generate triangle meshes, producing compact, artist-friendly triangulations. MeshAnything~\cite{chen2024meshanything} uses a VQ-style mesh tokenizer together with a shape-conditioned transformer to produce meshes from point clouds. To address long-range dependencies and connectivity issues in sequence-based mesh generation, MeshRipple~\cite{lin2025meshripple} proposes a topology-aligned frontier-expansion strategy to generate large meshes while maintaining structural coherence.
Finally, ProcGen3D~\cite{zhang2025procgen3d} predicts neural procedural graph representations from images and then decodes them with a procedural generator into detailed geometry, bridging learning-based reconstruction with controllable procedural structure.

Recent learning-based methods employ neural architectures to reconstruct or generate 3D trees from sparse observations. TreeON uses orthophotos and a corresponding digital surface model, but does not explicitly recover skeletal topology~\cite{grammatikaki2026treeon}. TreesFormer instead uses a multimodal autoregressive transformer to predict a compact parametric L-system from orthophoto features and DSM point clouds~\cite{grammatikaki-2026-treesformer}. Wang et al.~\cite{wang2025autoregressive} introduce an efficient hourglass transformer for autoregressive skeletal-tree generation, supporting unconditional generation, image- and point-cloud-conditioned synthesis, and time-varying tree growth. Xu et al.~\cite{XU2024104074} generate explicit tree models from canopy point clouds by first predicting skeletal-node coordinates and then using a graph neural network to infer node attributes and connectivity, enabling efficient reconstruction at forest scale.

Unlike these methods, our goal is a scene-scale pipeline that generates complete 3D tree and forest models directly from a single top-down RGB image. Our method derives per-tree geometric conditions through instance segmentation and monocular depth estimation, generates skeletal graphs, converts them into branch meshes with foliage, and arranges the resulting trees within the reconstructed scene. Operating on widely available UAV imagery is particularly valuable for forest applications such as biomass estimation~\cite{FAN2022109211} and carbon sequestration~\cite{TANG2024103903}.

\section{Overview}

As illustrated in Fig.~\ref{fig:overview} \circledtext{2}, our method aims to generate plausible 3D tree models from perspective top-down images captured by UAVs or satellites. We use existing foundational machine learning approaches to compute an individual point cloud for each tree by performing instance segmentation~\circledtext{3}, depth prediction~\circledtext{4}, camera~\circledtext{5}, position, and species estimation~\circledtext{6}. The resulting point clouds \circledtext{7} approximate the visible canopy surfaces and constrain the spatial extent and overall shape of the trees. Since the trunk and most of the inner branching structure remain occluded, we treat these observations as conditions for generative modeling rather than geometry from which we can directly reconstruct complete trees.
For each tree instance, our graph-generative model, \name\
(Fig.~\ref{fig:overview}~\circledtext{9}), generates a three-dimensional skeletal graph conditioned on the point cloud and species (Fig.~\ref{fig:overview} \circledtext{10}). \name\ comprises two stages.
In Stage~1, a variational autoencoder learns a compact continuous representation of skeletal tree graphs. Each graph is represented as an ordered sequence of nodes described by their positions, radii, and parent relations, which jointly encode the graph geometry and topology. In Stage~2, a conditional flow-matching model based on a Diffusion Transformer transforms Gaussian noise into the resulting latent representation, conditioned on features extracted from the point cloud and on the species. The frozen autoencoder decoder then decodes the generated latent representation into a rooted three-dimensional skeletal graph. By learning a conditional distribution of tree structures, \name\ accommodates the ambiguity of the top-down input: multiple plausible branching configurations may be consistent with the same observed canopy.

We then convert the generated skeleton into a branch surface mesh~(Fig.~\ref{fig:overview}~\circledtext{11}) and procedurally generate the foliage~(Fig.~\ref{fig:overview}~\circledtext{12}), producing a complete 3D tree model~(Fig.~\ref{fig:overview}~\circledtext{13}). The individual models are then placed at the computed positions (Fig.~\ref{fig:overview}~\circledtext{14}). We train the graph-generative model entirely on synthetic pairs of skeletal graphs and top-down point clouds obtained from procedurally generated tree models (Fig.~\ref{fig:overview}~\circledtext{1}, \circledtext{8}). This avoids the need for ground-truth skeletal annotations of real trees while enabling the model to learn species-dependent branching structures.

\section{Method}
In the following sections, we describe the components of our method, including extracting per-tree point clouds, conditionally generating skeletal branch graphs, and converting them into complete 3D tree models with detailed branch and foliage geometry.

\subsection{Image Data Processing}
\label{ssec:image-data-processing}

\begin{figure}[t]
\centering
\includegraphics[width=1\columnwidth]{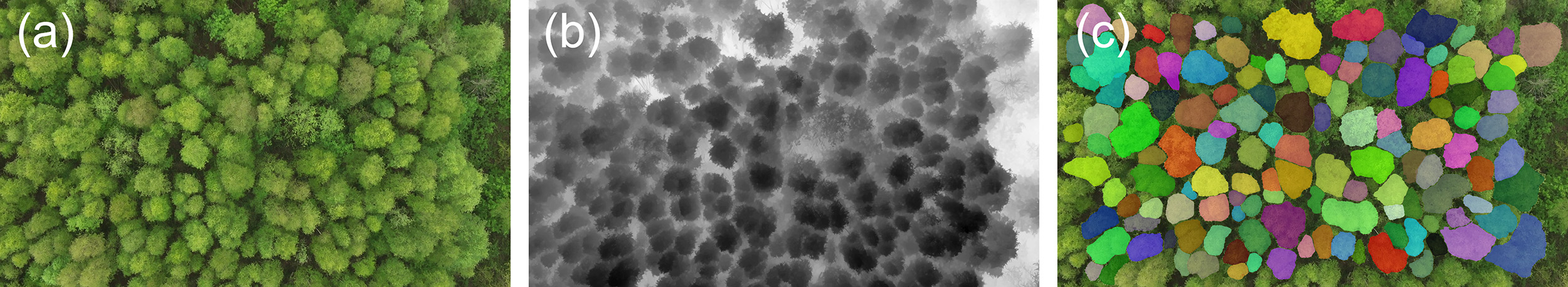}
\vspace{-4mm}
\caption{Instance extraction: The input to our method is top-down images captured by UAVs (a) or obtained from an online GIS platform, such as OpenStreetMap. We then use Depth~Pro~\cite{bochkovskiy2025depth} to compute a metric depth image (b) and SAM~3~\cite{carion2025sam3} for estimating instance masks of individual trees~(c).}
\vspace{-1mm}
\label{fig:scene_data}
\Description{Top-down image, estimated depth image, and instance masks of individual trees.}
\end{figure}

Given a UAV or satellite RGB image (Fig.~\ref{fig:scene_data}a), we first use Depth Pro~\cite{bochkovskiy2025depth} to estimate a dense metric depth map for the selected frame (Fig.~\ref{fig:scene_data}b). We then apply Segment Anything 3 (SAM~3)~\cite{carion2025sam3} to compute instance segmentation masks for the individual tree crowns (Fig.~\ref{fig:scene_data}c). As SAM~3 occasionally fails to detect individual trees, particularly in scenes with dense or overlapping canopies, we manually add missed masks for tree instances. While the camera parameters for back-projection for videos can be obtained with AnyCam~\cite{wimbauer2025anycam} -- which jointly estimates the camera trajectory and intrinsics -- we manually determine camera properties for still frames (e.g., from Google Earth).

The instance segmentation masks are used to stencil the dense depth image to generate individual depth maps for each tree. We then use the estimated camera parameters to back-project the depth map of each tree into a top-down point cloud. These point clouds approximate the visible canopy surface and constrain the position, spatial extent, and overall shape of the corresponding trees. To obtain the species conditioning required by the graph-generative model, we train a PointNet classifier~\cite{qi2017pointnet} on the synthetic per-tree point clouds and their known species labels. At inference time, the classifier assigns one of the supported species to each extracted point cloud, and the predicted label is passed to the conditional skeletal-graph generator. In addition, we use the instance masks to estimate the position of each tree. Together with the camera parameters, these positions are used to arrange the individually generated tree models into the final forest scene.

A key insight of our approach is that we can train our graph-generative model on synthetic tree point clouds, while using real tree point clouds at inference time. However, although synthetic and real point clouds are generated in the same manner -- from a top-down image through Depth~Pro followed by back-projection -- the real point clouds still differ from the training point clouds.
For the synthetic training data, we rendered the trees with known camera properties, such as height and field of view.
For a real scene, we can estimate the camera intrinsics and height above the ground.
For trees, the estimated depth from Depth~Pro is not always precise, and the resulting point clouds are often misplaced (17 to 49~m above the scene ground).
Furthermore, instance detection models often detect trees in top-down images as ``blobs'' of pixels (rather than individual branches), because they cannot easily distinguish leaf pixels from ground pixels.
Rendered images of trees, by contrast, often show more precise silhouettes.

\begin{figure}[t]
    \centering
    \includegraphics[width=\linewidth]{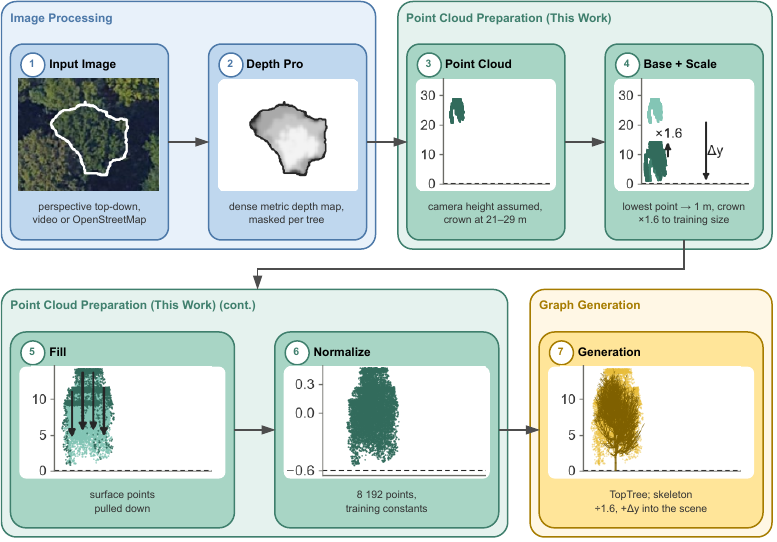}
    \caption{Point cloud preparation for one maple tree of an urban scene: The crown of a tree is segmented in the perspective top-down image \circledtext{1} and Depth~Pro estimates the depth map \circledtext{2}. The back-projected point cloud floats above the scene ground, as we can only estimate the camera height \circledtext{3}. The point cloud is centered, shifted down by \(\Delta y\), and scaled up by \(a = 1.6\) about its base \circledtext{4}; light points show the crown as delivered, mid points after the shift, and dark points after scaling. We move some surface points down into the crown \circledtext{5}; we keep the dark points and move the light points. The point cloud is normalized and sampled to 8,192 points \circledtext{6}. \name\ generates the skeletal graph of the branching structure \circledtext{7}.}
    \label{fig:pointcloud-figure}
\Description{Steps from a segmented tree crown to a normalized point cloud and the generated skeletal graph.}
    \vspace{-2mm}
\end{figure}

To overcome these differences, we adjust the real point clouds before inference.
First, we shift the center of the point cloud horizontally at \((c_x,\,c_z)\) and shift it until its lowest point sits 1~m above the root \((\Delta y)\).
Second, we compare the width \(w\) and the visible height \(h\) of the point cloud with the smallest width \(w_{\min}\) and height \(h_{\min}\) among the training point clouds of the corresponding species and scale the point cloud about its base by a factor of
\begin{equation}
    a = \min\!\left(4,\;\max\!\left(w_{\min}/w,\; (h_{\min} - 1\,\mathrm{m})/h\right)\right).
\end{equation}

Finally, we keep 30\% of the surface points and move the remaining 70\% straight down to
\(y' = y_0 + u\,(y - y_0)\)
where \(y_0\) represents the point cloud base and \(u \sim \mathrm{Beta}(4, 2)\).
After generating a skeletal graph, we transform it back into the original point cloud by scaling it by \(1/a\) about the same base and adding \((c_x,\, \Delta y,\, c_z)\) to every node.

\begin{figure*}[t]
    \centering
    \includegraphics[width=\linewidth]{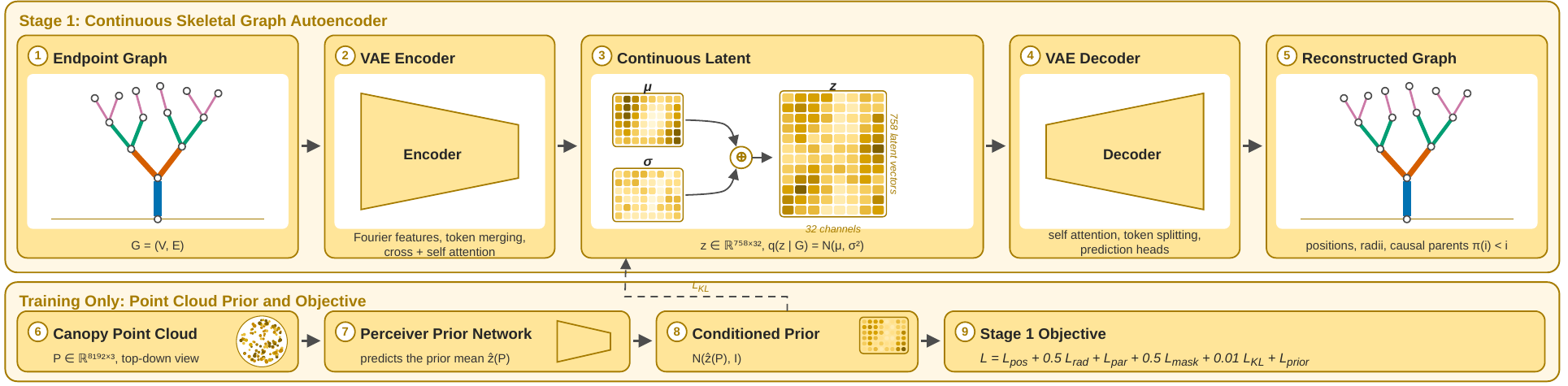}
    \vspace{-6mm}
    \caption{Stage~1 continuous skeletal graph autoencoder: The endpoint graph \circledtext{1} is encoded \circledtext{2} into a Gaussian posterior over \(758\times32\) latent vectors \circledtext{3}, which the decoder \circledtext{4} maps back to node positions, radii, a validity mask, and causal parents \(\pi(i)<i\) \circledtext{5}. During training only, a Perceiver prior network \circledtext{7} predicts \(\widehat{\mathbf{z}}(\mathbf{P})\) from the canopy point cloud \circledtext{6}; the resulting conditioned prior \(\mathcal{N}(\widehat{\mathbf{z}}(\mathbf{P}),\mathbf{I})\) \circledtext{8} regularizes the posterior via \(\mathcal{L}_{\mathrm{KL}}\) (dashed) alongside the reconstruction terms \circledtext{9}.}
    \label{fig:treeflow-stage1}
\Description{Diagram of the Stage 1 skeletal graph autoencoder.}
\end{figure*}
\begin{figure}[t]
    \centering
    \includegraphics[width=\linewidth]{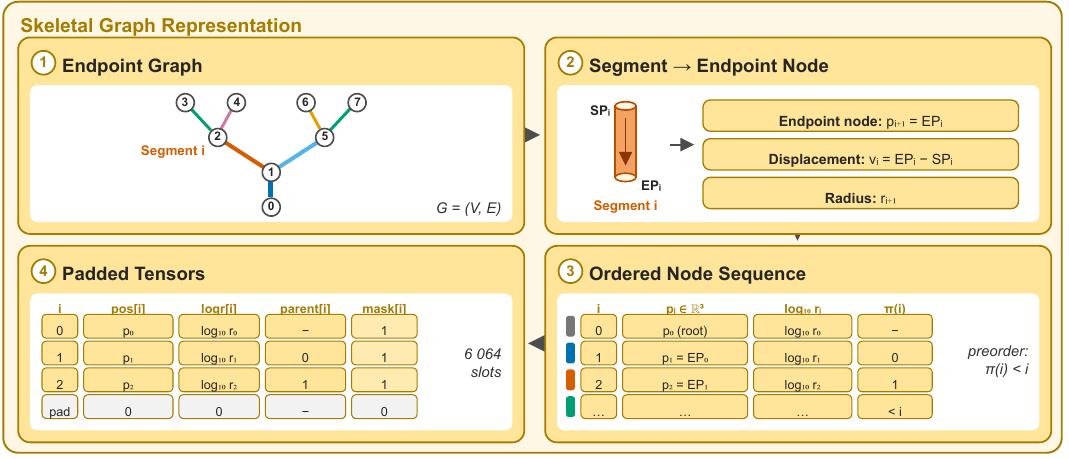}
    \vspace{-4mm}
    \caption{Skeletal graph preprocessing: \circledtext{1} The input skeleton is represented as a rooted endpoint graph. \circledtext{2} Each segment contributes its endpoint position and radius as a new graph node. \circledtext{3} A deterministic preorder traversal converts the graph into an ordered endpoint sequence in which every parent precedes its children. \circledtext{4} The sequence is padded to a fixed length and represented by position, log-radius, parent-index, and validity-mask tensors.}
    \label{fig:treeflow-graph-sequence}
\Description{Diagram of the conversion of a skeleton into an ordered and padded endpoint sequence.}
    \vspace{-4mm}
\end{figure}

\subsection{Skeletal Graph Representation}
\label{ssec:skeletal-graph-representation}

The model represents a tree skeleton as an ordered sequence of graph nodes with continuous attributes. Directly generating this sequence would require the model to predict its topology and geometry while maintaining valid connectivity. Following the latent approach to structured geometry used in MeshFlow~\cite{Li_2026_CVPR}, we first train a variational autoencoder (VAE) that maps the skeletal graph to a compact continuous
latent representation and reconstructs the graph from this representation.
This autoencoder constitutes Stage~1 of our graph-generative model and provides the latent representation used in Stage~2 (Sec.~\ref{ssec:conditional-skeletal-graph-generation}) for conditional flow matching~\cite {lipman2022flow}.

We first convert each skeleton into a rooted endpoint graph \(G=(V,E)\), where segment endpoints serve as nodes and branch segments as edges (Fig.~\ref{fig:treeflow-graph-sequence} \circledtext{1}). For a skeleton with \(S\) segments, we obtain \(S+1\) nodes by retaining the root start point as \(\mathbf{p}_0\) and assigning each segment endpoint to \(\mathbf{p}_{i+1}=\mathrm{EP}_i\). This approach ensures each segment corresponds to a single edge and includes all branching points and branch tips in the graph. In contrast, using only segment start points would create coincident nodes at branching points and exclude terminal endpoints.

For each segment \(i\), we compute the displacement between its start point \(\mathrm{SP}_i\) and
endpoint \(\mathrm{EP}_i\) as \(\mathbf{v}_i=\mathrm{EP}_i-\mathrm{SP}_i\) and assign \(\mathbf{p}_{i+1}=\mathrm{EP}_i\) with radius \(r_{i+1}\) to the corresponding endpoint node (Fig.~\ref{fig:treeflow-graph-sequence} \circledtext{2}). We serialize the graph with \(N\) nodes as \(\mathbf{X}=(\mathbf{x}_0,\ldots,\mathbf{x}_{N-1})\), where each element contains the absolute endpoint position \(\mathbf{p}_i\in\mathbb{R}^3\), the logarithmic radius \(\log_{10}(r_i)\), and the parent index \(\pi(i)\) (Fig.~\ref{fig:treeflow-graph-sequence} \circledtext{3}). Beginning at the root, a deterministic preorder traversal guarantees \(\pi(i)<i\) for every subsequent node.

We predict absolute endpoint positions to supervise each node directly and to prevent the accumulation of local errors along extended paths. Simultaneously, we provide the encoder with the parent-relative offset \(\mathbf{p}_i-\mathbf{p}_{\pi(i)}\), which encodes the direction and length of the incoming segment. The sequence order restricts each parent prediction to preceding nodes, and a validity mask distinguishes graph nodes from padding. The VAE then jointly maps all valid nodes to the continuous latent matrix \(\mathbf{z}\in\mathbb{R}^{758\times32}\)(Fig.~\ref{fig:treeflow-graph-sequence} \circledtext{4}). As a result, each latent vector can represent information from the entire graph rather than from an individual node. In Appendix~\ref{ssec:appendix-graph-construction}, we provide further details.

\begin{figure*}[t]
    \centering
    \includegraphics[width=\linewidth]{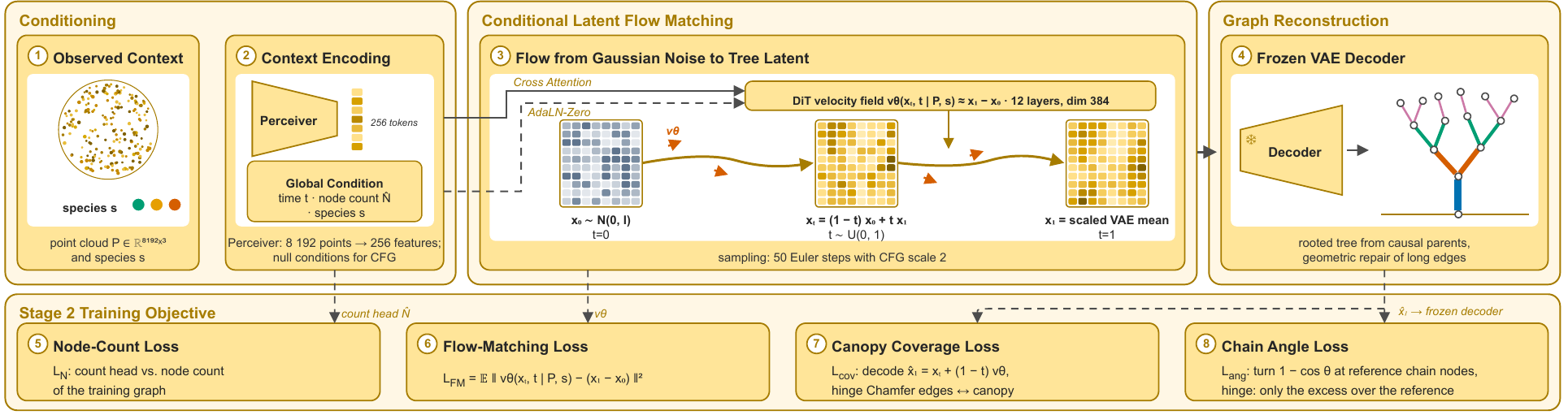}
    \caption{Stage~2 conditional latent flow matching: Point cloud and species \circledtext{1} are encoded into cross-attention features and a global condition of \(t\), predicted node count, and species \circledtext{2}. A DiT velocity field \(\mathbf{v}_{\theta}\) transports Gaussian noise \(\mathbf{x}_0\) to the scaled Stage~1 latent \(\mathbf{x}_1\) \circledtext{3}; a frozen VAE decoder reconstructs and repairs the tree \circledtext{4}. Training combines the node-count loss \(\mathcal{L}_{N}\) \circledtext{5}, flow-matching loss \(\mathcal{L}_{\mathrm{FM}}\) \circledtext{6}, and, on the one-step estimate \(\widehat{\mathbf{x}}_1\), the canopy coverage loss \(\mathcal{L}_{\mathrm{cov}}\) \circledtext{7} and the chain-angle loss \(\mathcal{L}_{\mathrm{ang}}\) \circledtext{8}.}
    \label{fig:treeflow-stage2}
\Description{Diagram of the Stage 2 conditional latent flow matching model.}
\end{figure*}

\subsection{Continuous Skeletal Graph Autoencoder}
\label{ssec:stage-architecture}

We call our two-stage conditional generator \name. Fig.~\ref{fig:treeflow-stage1} shows our Stage~1 architecture, which adapts the VAE from MeshFlow~\cite{Li_2026_CVPR} and includes a Perceiver prior network~\cite{jaegle2021perceiver} during training.
An overview of our graph preprocessing is shown in Fig.~\ref{fig:treeflow-graph-sequence}.
The encoder first maps the continuous node attributes, comprising the absolute position, parent-relative offset, and logarithmic radius, to sinusoidal Fourier features and projects them into node embeddings.
We separately add a sinusoidal positional encoding to represent each node's position in the ordered sequence. Token merging then combines neighboring embeddings into a fixed number of latent vectors.
Through cross-attention, the resulting latent vectors gather context from the full node sequence, while self-attention captures relationships among them.
As in a standard VAE, the encoder predicts a mean and variance for every latent value and samples the continuous representation \(\mathbf{z}\) from the resulting Gaussian distribution during training.

The decoder first applies self-attention across the latent vectors, allowing each vector to get information from the others. Token splitting then expands the fixed latent set to the maximum sequence length. Each sequence position represents a possible graph node, and a validity head distinguishes reconstructed nodes from padding. Learned queries for these positions attend to the latent features, while separate prediction heads recover the node positions, logarithmic radii, and parent queries and keys. To determine the topology, the decoder computes scaled inner products between the query of each non-root node \(i\) and the keys of all preceding valid nodes, then assigns the parent with the highest score. Restricting this choice to \(\pi(i)<i\) prevents cycles and directly produces a rooted tree without constructing a minimum spanning tree.

Unlike a standard VAE with a zero-centered prior, we condition the prior on the observed canopy. A point cloud prior network based on the Perceiver prior network predicts its mean~\(\widehat{\mathbf{z}}(\mathbf{P})\), and we regularize the posterior toward the Gaussian distribution~\(\mathcal{N}(\widehat{\mathbf{z}}(\mathbf{P}),\mathbf{I})\).

\textbf{Training Objective.}
The Stage~1 objective reconstructs node geometry, tree topology, and graph size while regularizing the continuous latent representation.  Our loss is defined as
\begin{equation}
\begin{aligned}
\mathcal{L}_{\mathrm{VAE}}
={}&
\mathcal{L}_{\mathrm{pos}}
+\lambda_{r}\mathcal{L}_{\mathrm{rad}}
+\lambda_{\mathrm{par}}\mathcal{L}_{\mathrm{par}} \\
&+\lambda_{\mathrm{mask}}\mathcal{L}_{\mathrm{mask}}
+\beta\mathcal{L}_{\mathrm{KL}}
+\lambda_{\mathrm{prior}}\mathcal{L}_{\mathrm{prior}}.
\end{aligned}
\end{equation}

The position and radius terms measure the mean squared errors between the predicted and reference endpoint positions \(\mathcal{L}_{\mathrm{pos}}\) and logarithmic radii \(\mathcal{L}_{\mathrm{rad}}\) over valid nodes. To reconstruct the topology, for every non-root node, we take the correct parent index from the input graph. The cross-entropy \(\mathcal{L}_{\mathrm{par}}\) then encourages the decoder to assign the highest probability to that parent. The mask term~\(\mathcal{L}_{\mathrm{mask}}\) uses binary cross-entropy to classify each sequence position as a node or padding and determines the number of reconstructed nodes.

The Kullback-Leibler term \(\mathcal{L}_{\mathrm{KL}}\) aligns the graph posterior with the conditioned prior \(\mathcal{N}(\widehat{\mathbf{z}}(\mathbf{P}),\mathbf{I})\). By stopping the gradient through the predicted prior mean, this update is restricted to the graph encoder. The term  \(\mathcal{L}_{\mathrm{prior}}\) subsequently trains the Perceiver prior network against the detached posterior mean. In Appendices~\ref{ssec:appendix-normalization} and~\ref{sec:appendix-stage1}, we provide details on the normalization factors, architecture, and loss weights.

\subsection{Conditional Skeletal Graph Generation}
\label{ssec:conditional-skeletal-graph-generation}

A summary of Stage~2 is shown in Fig.~\ref{fig:treeflow-stage2}. After training Stage~1, we freeze the VAE and cache the posterior mean of every training graph. A global scale normalizes the root-mean-square of the cached values. We denote the resulting tree latent by \(\mathbf{x}_1\) and draw the initial latent \(\mathbf{x}_0\) of the same shape from the standard Gaussian distribution \(\mathcal{N}(\mathbf{0},\mathbf{I})\). This Gaussian source distribution belongs to the flow model and differs from the conditioned prior used to regularize the VAE in Stage~1. Since Stage~2 models the complete posterior mean, the point cloud conditions the velocity field rather than shifting the initial noise distribution. At each training step, a uniformly sampled \(t\sim\mathcal{U}(0,1)\) defines the linear interpolation \(\mathbf{x}_t=(1-t)\mathbf{x}_0+t\mathbf{x}_1\). A Diffusion Transformer (DiT)~\cite{peebles2023scalable} receives \(\mathbf{x}_t\) and predicts the velocity \(\mathbf{x}_1-\mathbf{x}_0\) toward the tree latent.

The DiT treats \(\mathbf{x}_t\) as an ordered sequence of latent vectors rather than as image patches. A linear layer projects each vector to the model dimension, and a sinusoidal positional encoding preserves its location in the latent sequence. Each DiT block combines self-attention among the latent vectors, cross-attention to the point cloud features, and a feedforward network. Adaptive Layer Normalization Zero (AdaLN-Zero) modulates these operations with a global condition derived from the sampled time, the predicted node count, and the tree species.

Stage~2 uses a second, independently trained Perceiver encoder to extract the conditioning features from the point cloud.
Unlike the Stage~1 Perceiver prior network, this encoder does not predict a VAE prior mean. Instead, its output provides the key and value memory for cross-attention in every DiT block. A separate head estimates the node count from the mean Perceiver feature, and we add its projection and a learned species embedding to the time condition. This estimate conveys the expected tree complexity without prescribing the output size, which the VAE decoder determines through its validity predictions. For classifier-free guidance, we jointly replace the point cloud features, predicted count, and species embedding with learned null conditions for a random subset of the training samples~\cite{ho2022classifier}.

At inference, classifier-free guidance steers the integration from Gaussian noise at \(t=0\) to the conditioned tree latent at \(t=1\). The frozen VAE decoder then recovers the node attributes and topology, after which a deterministic graph repair ensures a connected rooted tree. We provide further details on the flow integration and graph repair operation in Appendix~\ref{ssec:appendix-inference-repair}.

\begin{figure}[t]
\centering
\includegraphics[width=1\columnwidth]{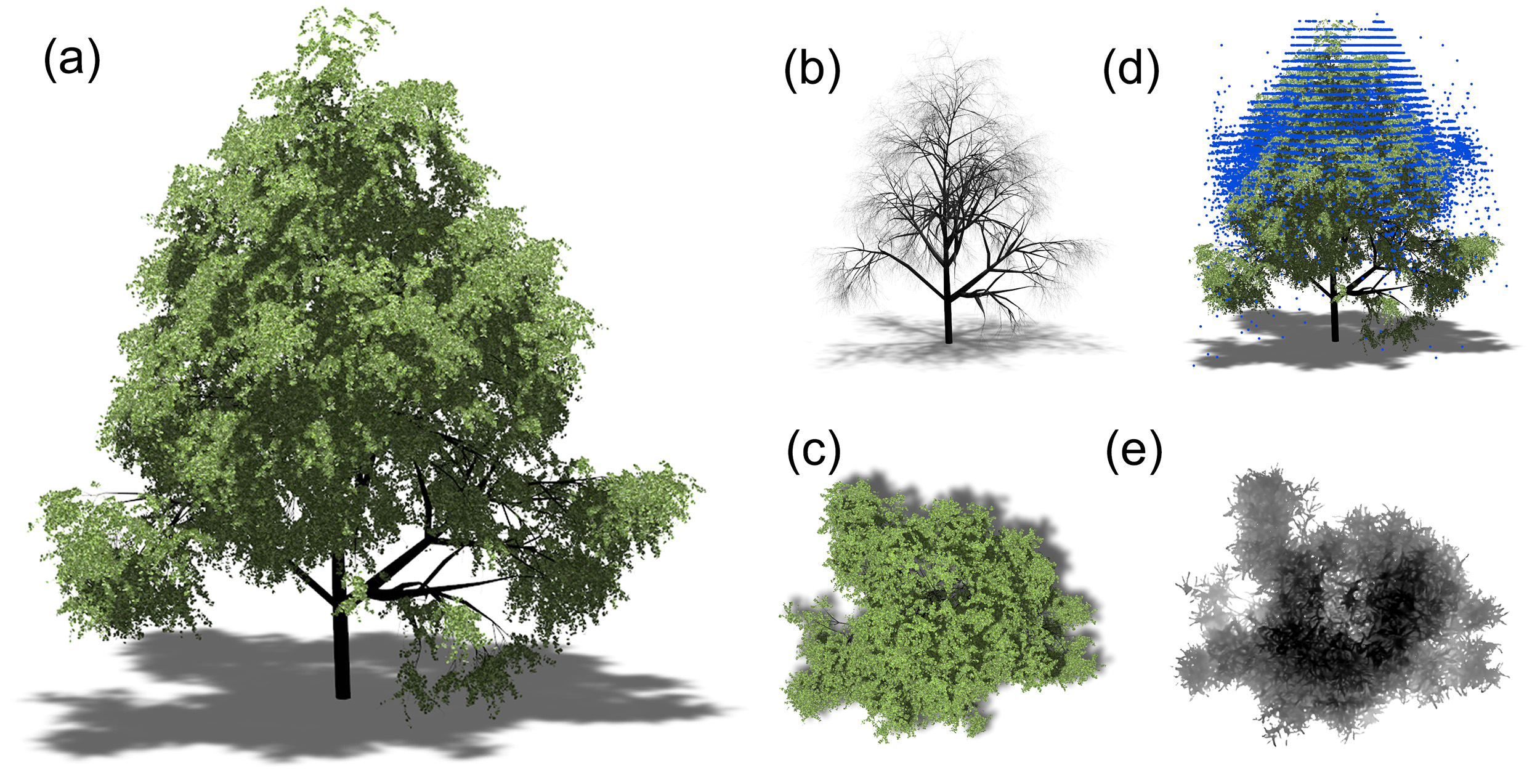}
\caption{For training our graph-generation model, we use a procedural model to generate a dataset of complex 3D models of trees (a, b). We render the tree models from a top-down perspective (c) and estimate their corresponding depth images with Depth Pro~\cite{bochkovskiy2025depth} (e). We then compute a point cloud (d) to condition our graph-generative model.}
\vspace{-2mm}
\label{fig:tree}
\Description{Procedural tree models, their top-down rendering, depth image, and point cloud.}
\end{figure}

\begin{figure*}[t]
    \centering
    \includegraphics[width=\linewidth]{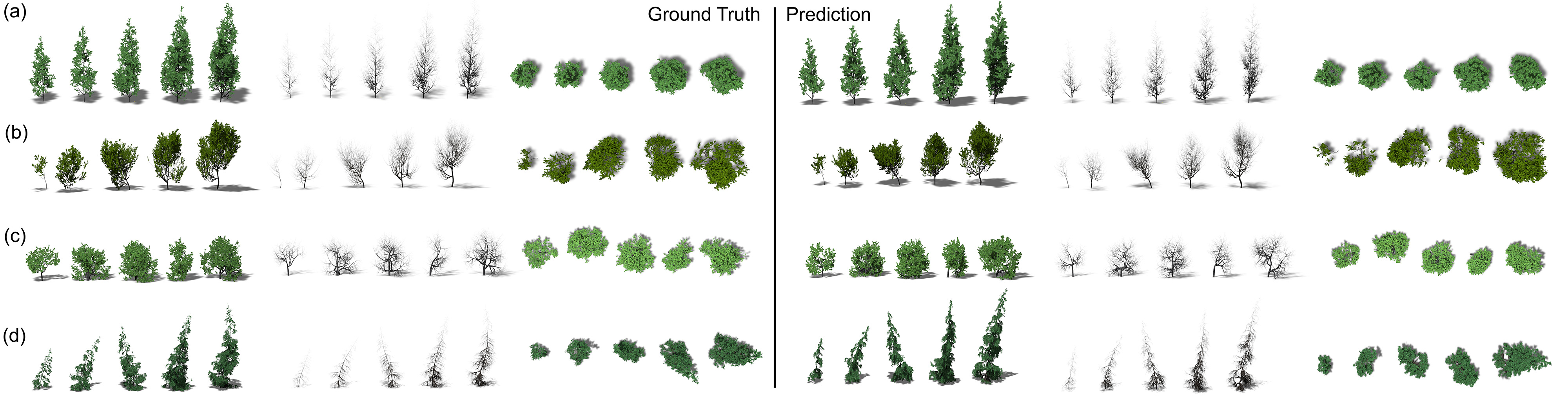}
    \vspace{-5mm}
    \caption{Comparison of reference (left) and \name\ predicted (right) 3D tree models of different tree species and growth stages: Poplar (a), Maple (b), Oak (c), and Pine (d). }
    \vspace{-1mm}
    \label{fig:species}
\Description{Reference and predicted 3D tree models of poplar, maple, oak, and pine.}
\end{figure*}

\textbf{Training Objective.}
The main objective is the typical flow matching loss to regress the conditional velocity field
\begin{equation}
\mathcal{L}_{\mathrm{FM}}=
\mathbb{E}_{\mathbf{x}_0,\mathbf{x}_1,t}
\left[
\left\lVert
\mathbf{v}_{\theta}(\mathbf{x}_t,t\mid\mathbf{P},s)-
(\mathbf{x}_1-\mathbf{x}_0)
\right\rVert_2^2
\right].
\end{equation}

An auxiliary node-count loss \(\mathcal{L}_{N}\) trains the point cloud encoder to estimate the number of graph nodes. The flow-matching loss acts only in the latent space and does not directly measure whether the decoded tree matches the observed canopy. We therefore add a differentiable geometric term. From the current latent and predicted velocity, we estimate the clean latent as \(\widehat{\mathbf{x}}_1=\mathbf{x}_t+(1-t)\mathbf{v}_{\theta}(\mathbf{x}_t,t\mid\mathbf{P},s)\)  and pass it through the frozen Stage~1 decoder. During training, the reference validity mask identifies the nodes, and the reference parent relations define the edges. We sample points along these decoded edges. Gradients pass through the decoder to the DiT, while the decoder parameters remain fixed.

Let \(C\) denote the sampled canopy points and \(E\) the decoded edge points, both projected onto the horizontal plane. With  \([a]_+=\max(0,a)\) and tolerance \(\tau\), the two directions share the directed distance
\begin{equation}
\mathcal{D}_{\tau}(A,B)=\frac{1}{|A|}\sum_{\mathbf{a}\in A}
\left[\min_{\mathbf{b}\in B}
\lVert\mathbf{a}_{xz}-\mathbf{b}_{xz}\rVert_2-\tau\right]_+.
\end{equation}
We set \(\mathcal{L}_{C\rightarrow E}=\mathcal{D}_{\tau}(C,E)\) and \(\mathcal{L}_{E\rightarrow C}=\mathcal{D}_{\tau}(E,C)\). The first term penalizes canopy regions that the decoded graph does not cover, whereas the second penalizes branches that extend beyond the observed canopy footprint.
Thus, their roles are asymmetric even though the final configuration weights them equally and defines the canopy coverage loss \(\mathcal{L}_{\mathrm{cov}}=\mathcal{L}_{C\rightarrow E}+ \mathcal{L}_{E\rightarrow C}\).
Numerically, this yields a symmetric bidirectional Chamfer loss. The hinge tolerance prevents small distances from forcing the internal skeleton onto the observed canopy surface.
The canopy coverage loss constrains the position of the skeleton, but not the direction in which a branch continues, since a strongly bent branch covers the same canopy region as a straight one.
We therefore add a second geometric term on the decoded node positions.
Let \(\mathcal{K}\) denote the chain nodes of the reference graph, that is, the valid nodes \(i\) with parent \(\pi(i)\) and exactly one child \(c(i)\).
For node positions \(\mathbf{Y}=(\mathbf{y}_i)_i\), we measure the turn at these nodes,
\begin{equation}
\kappa_i(\mathbf{Y})=1-\cos\angle\left(
\mathbf{y}_i-\mathbf{y}_{\pi(i)},\;
\mathbf{y}_{c(i)}-\mathbf{y}_i\right).
\end{equation}
Since the reference trees are curved themselves, we penalize only the excess turn of the decoded node positions \(\widehat{\mathbf{Y}}\) over the reference positions \(\mathbf{Y}\),
\begin{equation}
\mathcal{L}_{\mathrm{ang}}=\mathbb{E}_{\mathbf{x}_0,\mathbf{x}_1,t}
\left[\frac{t}{\max(1,|\mathcal{K}|)}\sum_{i\in\mathcal{K}}
\left[\kappa_i(\widehat{\mathbf{Y}})-\kappa_i(\mathbf{Y})\right]_+\right].
\end{equation}
The one-sided hinge preserves the reference curvature and suppresses zigzag patterns introduced by the flow along straight branch segments.
The factor \(t\) reduces this term's influence at small \(t\), when \(\widehat{\mathbf{x}}_1\) is still dominated by noise.
The complete loss for Stage~2 is \(\mathcal{L}_{\mathrm{Stage\,2}}=\mathcal{L}_{\mathrm{FM}}+ \lambda_N\mathcal{L}_{N}+\lambda_{\mathrm{cov}}\mathcal{L}_{\mathrm{cov}}+\lambda_{\mathrm{ang}}\mathcal{L}_{\mathrm{ang}}\). In Appendix~\ref{sec:appendix-stage2}, we report more details on architecture and loss functions.

\section{Implementation Details}
\label{sec:implementation}

We train \name\ exclusively on synthetic data. In this section, we describe how we procedurally generate paired tree skeletons and point clouds, prepare the skeletal graphs as training targets, and train and sample both stages. We generated the synthetic dataset on a workstation with an NVIDIA GeForce RTX~4090 GPU, an Intel Core i9-13900 processor, and 128~GB of system memory. A custom OpenGL-based rendering framework is used for rendering and for generating the training images.

\begin{figure}[t]
\centering
\includegraphics[width=1\columnwidth]{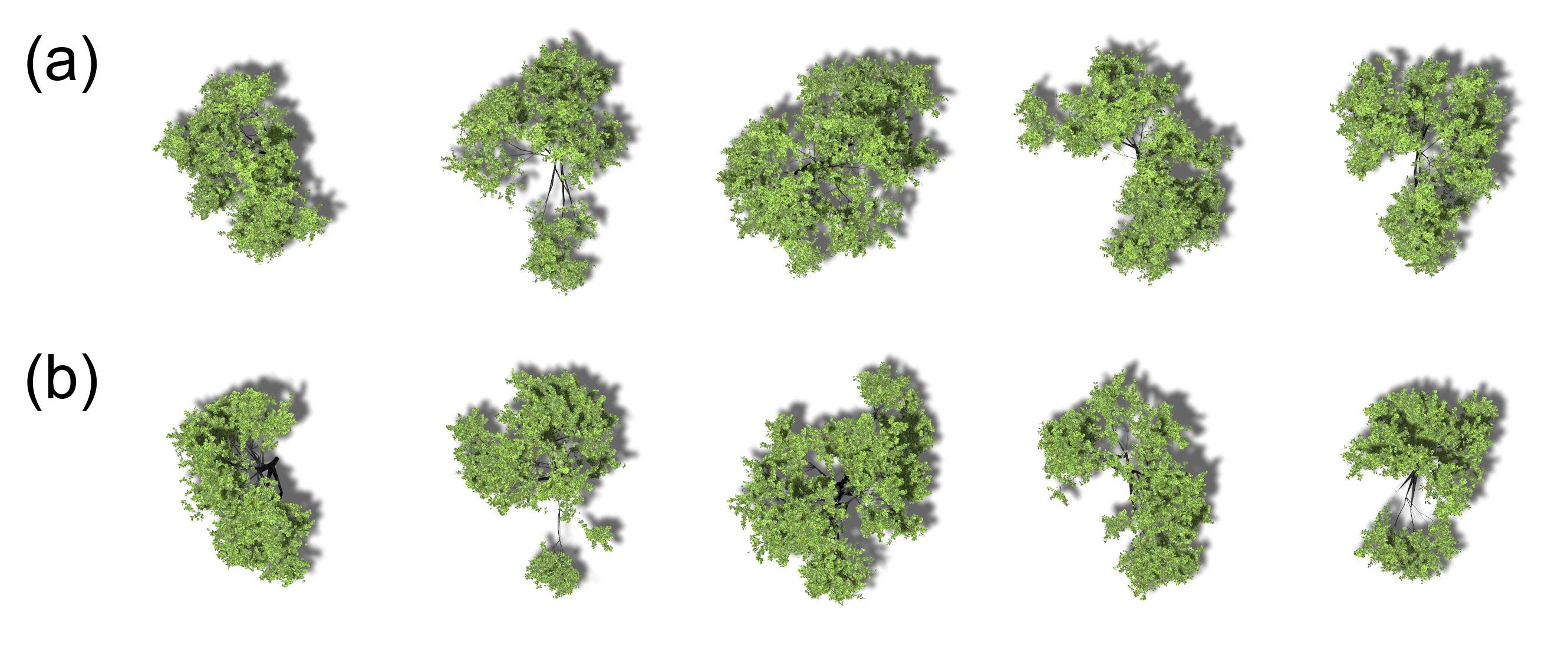}
\vspace{-7mm}
\caption{Reference (a) and predicted (b) models of birch trees. By conditioning graph generation on 3D point clouds, our method generates branching structures that closely resemble the original tree models.}
\vspace{-2mm}
\label{fig:birch}
\Description{Reference and predicted models of birch trees.}
\end{figure}

\textbf{Data Generation. }
\label{ssec:synthetic-data-generation}
To obtain the paired data required to train \name, we use a state-of-the-art model~\cite{Li:2021:SingleImageReconstruction} to synthesize a large collection of geometrically detailed trees (Fig.~\ref{fig:tree}a, b). Our dataset contains 50,000 tree models of five species, with 10,000 instances each of poplar, pine, oak, maple, and birch (Figs.~\ref{fig:species}, \ref{fig:birch}). After constructing the branch mesh, we procedurally attach twigs and leaves to the thinner branches. For twigs, we use a procedural model~\cite{Li:2021:SingleImageReconstruction}, while leaves are modeled as textured quads. Parameters such as leaf size, drooping angle, and spacing along each branch control their placement and appearance. Adjusting these parameters allows us to vary foliage density and orientation while maintaining a consistent distribution across the tree crown.

To produce the point clouds for conditioning the graph-generative model, we render each synthetic tree using vertically oriented cameras positioned at a height of 80 meters and a vertical field of view of 35 degrees (Fig.~\ref{fig:tree}c). We apply Depth~Pro to the images and estimate its metric depth map, reproducing the depth-estimation stage described in Sec.~\ref{ssec:image-data-processing} (Fig.~\ref{fig:tree}e). We back-project the estimated depth values using the corresponding camera parameters to obtain three-dimensional top-down point clouds representing the visible canopy surface (Fig.~\ref{fig:tree}d) and use them as the geometric condition along with the skeletal graphs as the target.

\begin{figure}[t]
\centering
\includegraphics[width=1\columnwidth]{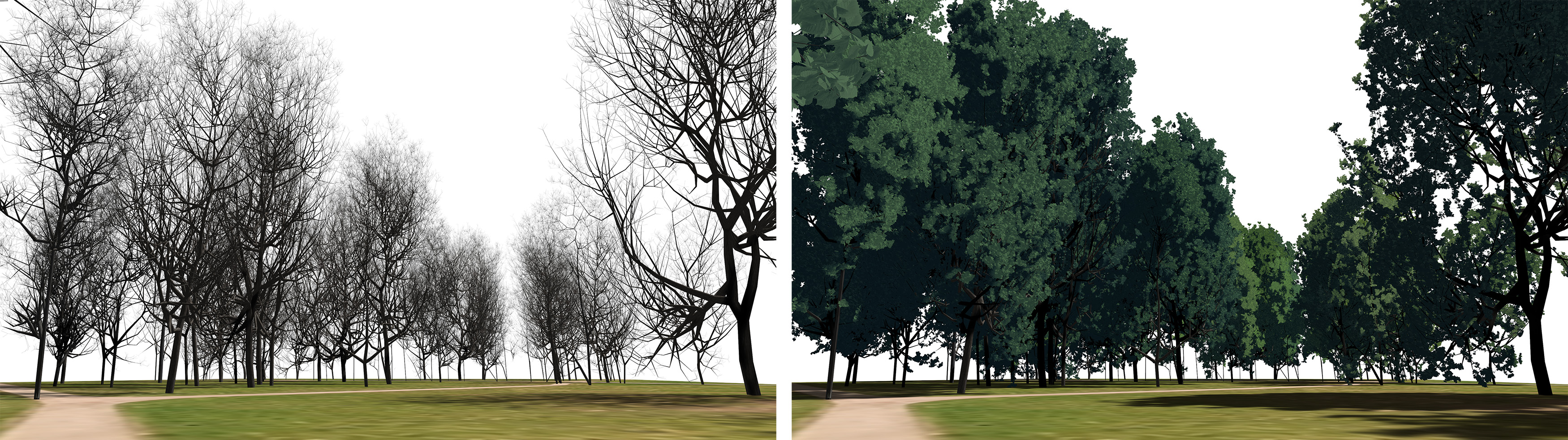}
\caption{An in-scene view of a complex scene with more than 100 trees. Our graph-generative approach enables generating complex skeletal graphs for trunks, major branches and twigs.}
\vspace{-2mm}
\label{fig:in_scene}
\Description{In-scene view of a reconstructed scene with more than 100 trees.}
\end{figure}

\begin{figure*}[t]
    \centering
    \includegraphics[width=\linewidth]{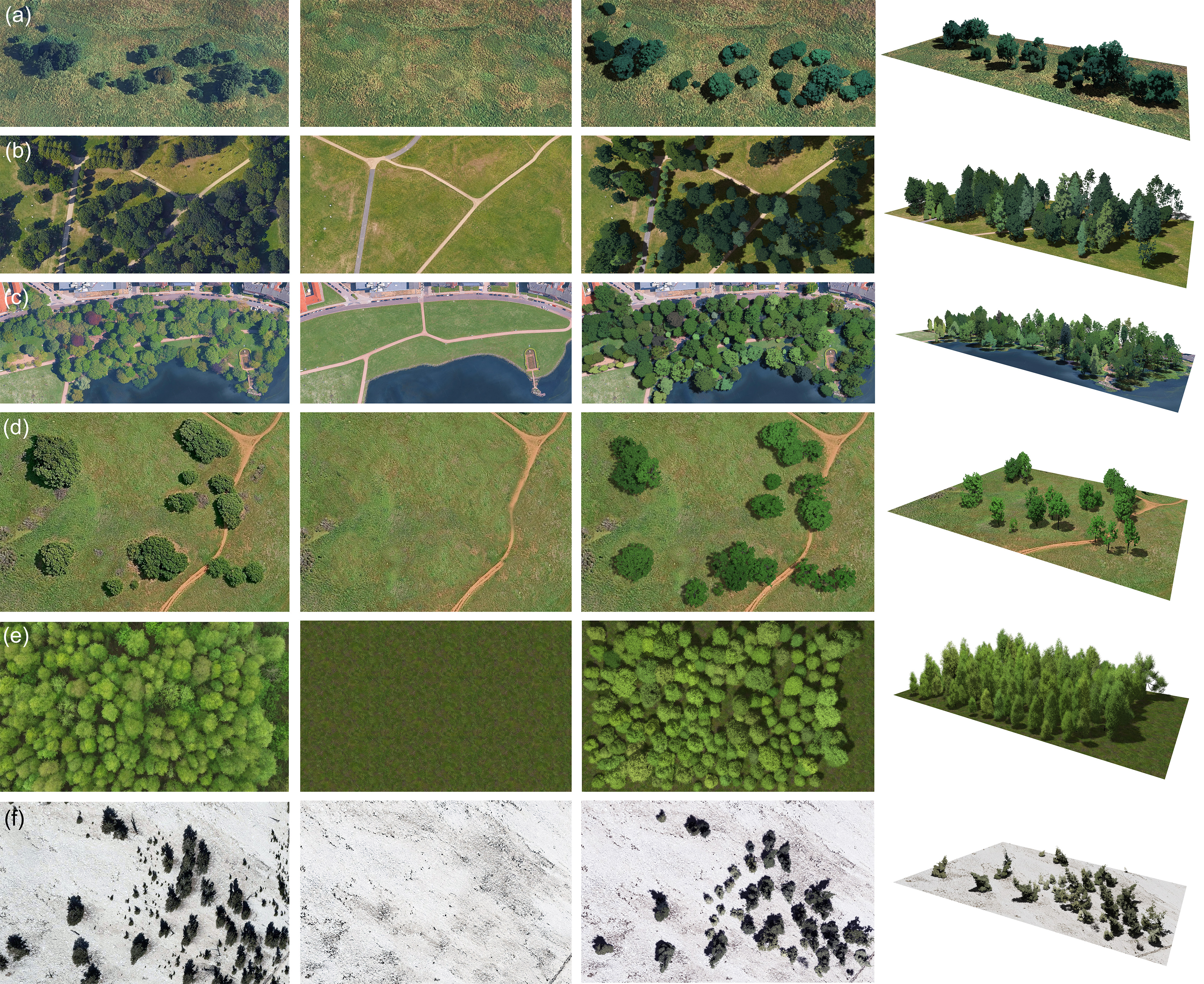}
    \vspace{-1mm}
    \caption{\name\ produces approximate vegetation reconstructions in urban and forest scenes. We use a top-down UAV- or satellite-captured image (first column). We then remove trees from the original image using an image-generative AI approach to obtain a ground texture without trees or their shadows (second column). Then we use our pipeline to segment and classify trees and compute their positions. Finally, we use our graph-generative model to generate complex 3D skeletal graphs, which we render as 3D meshes (third and fourth columns). Leaves are procedurally added to the branch mesh.}
    \label{fig:result-scene1}
\Description{Input images, ground textures without trees, and reconstructed scenes.}
\end{figure*}

\textbf{Data Preprocessing. }
\label{ssec:preprocessing}
The synthetic skeletal graphs contain segment identifiers, parent identifiers, segment endpoints, and start and end radii. At branching points, multiple sibling segments may share the same identifier. Consequently, a child's parent identifier can refer to more than one candidate segment, making the graph connectivity ambiguous. We resolve this ambiguity by first assigning a unique index to every segment and then identifying the parent through geometric continuity: among the segments with the referenced identifier, we select the candidate whose endpoint is closest to the child's start point. After removing zero-length segments, we traverse the graph from its root and verify that all remaining segments form a single connected tree. The conversion of the corrected segment hierarchy into an ordered endpoint graph and the associated consistency checks are described in Appendix~\ref{ssec:appendix-graph-construction}.

We normalize both the skeletal graphs and their corresponding point clouds across all five species. Specifically, we center the coordinates using the mean tree centroid and scale them by the inverse of the mean tree extent. We apply the same scale factor to segment displacements, branch radii, and point cloud coordinates. This joint transformation preserves each tree's relative dimensions and systematic size differences among species. We then standardize the endpoint coordinates and logarithmic radii using statistics estimated from the training set. Before standardization, we mapped the radii to logarithmic space and clipped them at the 0.1 and 99.9 percentiles of the training distribution to reduce the influence of extreme values. We report the exact coordinate transform, normalization statistics, radius bounds, and graph-size limits in Appendix~\ref{ssec:appendix-normalization}.

Finally, we uniformly sample 8,192 points from each point cloud, which initially contains 20,000 points. A deterministic seed assigned to each tree makes this subset reproducible across preprocessing runs. \name\ uses the resulting point set for the Perceiver prior network in Stage~1 and as the geometric condition in Stage~2.

\textbf{\name\ Training Details.}
We implemented \name\ in PyTorch 2.10.0 and trained it on one NVIDIA RTX PRO 6000 Blackwell Server Edition. We train only on trees whose endpoint graph has at most 6,000 nodes. After this restriction, the final five-species dataset contained 31,532 training and 1,634 validation trees (Appendix~\ref{ssec:appendix-data-split}).
In Stage~1, we padded each endpoint graph to 6,064 node slots and merged groups of eight slots into 758 latent vectors with 32 channels. The encoder and decoder used an embedding dimension of 256, six layers, and eight attention heads. We trained the complete Stage~1 with a batch size of 16 and an AdamW optimizer with an initial learning rate of \(6\times10^{-4}\). Detailed optimization and checkpoint-selection settings for Stage~1 and Stage~2 are provided in Appendices~\ref{ssec:appendix-stage1-training} and~\ref{ssec:appendix-stage2-training}.
Stage~2 used a 12-layer DiT with an embedding dimension of 384 and six attention heads.
Its Perceiver encoder mapped 8,192 points to 256 latent features. Training used batches of 48 samples, AdamW, and uniformly sampled \(t\). We first trained for at most 400 epochs with an initial learning rate of \(3\times10^{-4}\) and without the chain angle loss, and then continued from those weights for at most 200 epochs with a learning rate of \(10^{-4}\) and the chain angle loss at weight 2. At inference, we used 50 Euler steps and classifier-free guidance with a scale of 2. The numerical integration and graph repair operation used during inference are described in Appendix~\ref{ssec:appendix-inference-repair}.

\begin{table}[t]
  \centering
  \caption{Inference performance of \name\ on six real scenes. Time per tree is the wall-clock time of sampling, decoding, and repair for one tree on an RTX A4500, given as range and mean; scene total is the sum over all trees in the scene. Time is reported in seconds.}
  \label{tab:scene-performance}
  \scalebox{0.9}{
  \begin{tabular}{lcccc}
    \hline
    Scene & Trees & Time per tree (mean) & Total time & \#Nodes \\
    \hline
    Fig.~\ref{fig:result-scene1} a  &  26 & 1.8--6.3 (4.0) & 105 & 208--5799 \\
    Fig.~\ref{fig:result-scene1} b  & 112 & 1.3--5.4 (2.9) & 330 & 337--5933 \\
    Fig.~\ref{fig:result-scene1} c  & 151 & 1.3--9.1 (3.3) & 504 & 217--5790 \\
    Fig.~\ref{fig:result-scene1} d  &  19 & 2.1--5.6 (3.9) & 75  & 723--5824 \\
    Fig.~\ref{fig:result-scene1} e  & 170 & 1.6--6.1 (3.3) & 554 & 339--5610 \\
    Fig.~\ref{fig:result-scene1} f  &  48 & 1.4--4.6 (2.3) & 109 & 247--4571 \\
    \hline
  \end{tabular}
  }
\end{table}
\begin{table}[t]
\centering
\caption{Mean cloud coverage and spill of generated trees and reference skeletons, averaged over the validation trees of each species. Coverage is the share of input points with a skeleton sample within $\tau$; spill is the share of skeleton samples without an input point within $\tau$, where $\tau$ is the median edge length of the reference skeletons of each species. Top-down point clouds are evaluated in the ground plane on all 399 maple, 368 pine, and 403 oak validation trees of the five-species model; complete clouds are evaluated in 3D on all 404 maple, 400 pine, and 412 oak validation trees. \#Nodes gives the range of node counts of the generated graphs.}
\label{tab:coverage}
\scalebox{0.85}{
\hspace{-3mm}
\begin{tabular}{lccccc}
\hline
& \multicolumn{2}{c}{Coverage$\uparrow$}
& \multicolumn{2}{c}{Spill$\downarrow$}
& \\
\cline{2-3}\cline{4-5}
Species & Reference & \name & Reference & \name & \#Nodes \\
\hline
\multicolumn{6}{l}{\emph{Top-down clouds}} \\
Maple & 99.3\,\%  & 97.4\,\% & 0.6\,\% & 2.6\,\% & 122--5,901 \\
Pine  & 100.0\,\% & 98.1\,\% & 0.0\,\% & 0.6\,\% & 201--5,940 \\
Oak   & 99.4\,\%  & 95.4\,\% & 2.1\,\% & 5.7\,\% & 176--5,597 \\
\hline
\multicolumn{6}{l}{\emph{Complete clouds}} \\
Maple & 100.0\,\% & 99.5\,\% & 5.3\,\% & 7.4\,\% & 127--5,457 \\
Pine  & 100.0\,\% & 100.0\,\% & 0.0\,\% & 0.0\,\% & 419--6,752 \\
Oak   & 100.0\,\% & 99.9\,\% & 0.1\,\% & 0.3\,\% & 65--6,776 \\
\hline
\end{tabular}
}
\end{table}

\section{Results and Validation}

We demonstrate \name's ability to approximately reconstruct urban and forest scenes qualitatively as well as quantitatively. Fig.~\ref{fig:teaser} and Fig.~\ref{fig:result-scene1} show vegetation reconstruction in urban parks and forest scenes from a single top-down aerial image. Our method extracts the individual tree crowns, estimates a point cloud and species label for each tree, and generates a corresponding 3D skeletal graph. The skeletons are converted into branch meshes, completed with procedural foliage, and placed at the positions estimated from the instance masks. The scene shown in Fig.~\ref{fig:teaser} contains 209 tree models. The examples shown in Fig.~\ref{fig:result-scene1} range from sparse groups of trees to dense parks and forests, including scenes with strongly overlapping canopies. For each input image, we use an image-generative AI model to remove the detected trees to obtain a ground texture. We then insert the generated models at their estimated positions. The top-down renderings show that \name\ produces coherent scene-level reconstructions while maintaining variation in tree size, shape, and species. Although the generated trees are not exact replicas of the unobserved branching structures, their geometry remains consistent with the visible canopy extent and depth profile.

Fig.~\ref{fig:species} compares reference and predicted trees across multiple growth stages for poplar, maple, oak, and pine. The predictions preserve the characteristic geometry of each species, including the narrow crowns of poplar and pine and the broader, more irregular canopies of maple and oak. They also reproduce the increase in tree size and structural complexity across growth stages. Although differences remain in individual fine branches and local crown shape, the predicted models closely match the overall height, canopy footprint, branching density, and species-specific appearance of the reference trees. Fig.~\ref{fig:in_scene} shows an in-scene view of Fig.~\ref{fig:result-scene1} (second row) to demonstrate the complexity of the generated branching structure of individual trees.

\begin{figure}[t]
    \centering
    \includegraphics[width=1.0\linewidth]{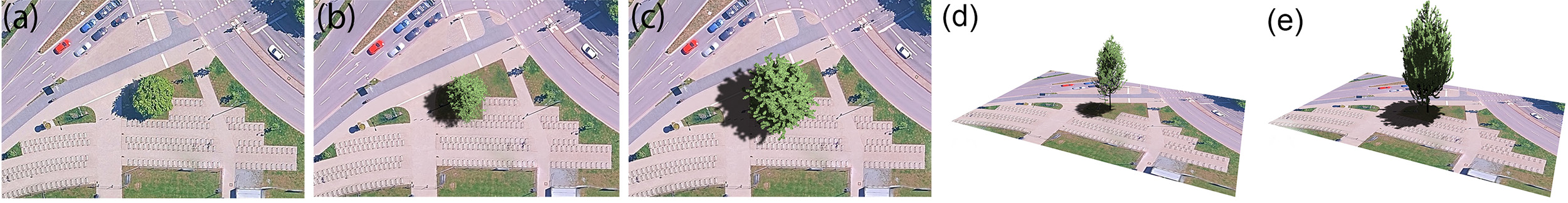}
    \vspace{-2mm}
     \caption{Using a procedural model to continue the growth of a reconstructed tree graph allows us to show how vegetation will continue to develop. Here we show the reconstruction of an approx. 30-year-old tree (b, d) from a top-down RGB image (a) to then develop it to a 50-year-old one (c, e).}
    \label{fig:single_growth}
\Description{Reconstructed tree and its continued growth from about 30 to 50 years.}
\end{figure}

In Fig.~\ref{fig:birch}, we compare reference and predicted models for five birch trees with different crown shapes. Conditioning the graph-generative model on the corresponding 3D point clouds allows \name\ to reproduce the overall canopy footprint, orientation, density, and asymmetry of each input tree. While the generated branching structures are not exact replicas of the references because most internal branches are occluded in the top-down observations, they remain geometrically plausible and closely follow the visible shape of the original models.
Fig.~\ref{fig:single_growth} demonstrates how the reconstructed skeletal graphs can be used beyond static reconstruction by serving as input to a procedural growth model. Starting from the approximately reconstructed 30-year-old tree obtained from the top-down RGB image, the procedural model continues its development to generate a plausible 50-year-old tree.

Table~\ref{tab:scene-performance} summarizes the inference performance of \name\ across the six scenes shown in Fig.~\ref{fig:result-scene1} containing between 19 and 170 trees. The trees have 208 to 5,933 nodes and can be generated in 1.3 to 9.1 seconds. Table~\ref{tab:coverage} shows that \name\ closely follows the input point clouds across all three species. For complete point clouds, coverage ranges from 99.5\% to 100.0\%, with spill remaining below 1\% for pine and oak and reaching 7.4\% for maple. Even from top-down observations, \name\ achieves 95.4--98.1\% coverage with at most 5.7\% spill. These results remain consistent across skeletons ranging from 65 to 6,776 nodes. This demonstrates \name's ability to generate trees with widely varying structural complexity while preserving the observed canopy geometry. Repeated samples for the same point cloud differ in their branching while keeping coverage and spill nearly unchanged (Appendix~\ref{app:sample-diversity}).

\begin{figure}[t]
    \centering
    \includegraphics[width=1.1\linewidth]{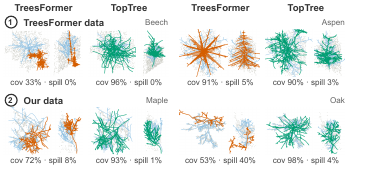}
    \vspace{-6mm}
    \caption{Reconstructions by TreesFormer~\cite{grammatikaki-2026-treesformer} (orange) and \name\ (green) on the TreesFormer dataset~\circledtext{1} and on ours~\circledtext{2}, top and side view over the input point cloud (gray) and the reference skeleton (light blue), with cloud coverage and spill per tree. On~\circledtext{1}, TreesFormer is shown with the released checkpoint (Appendix~\ref{ssec:treesformer-training}).}
    \label{fig:comparison-treesformer}
\Description{Skeletons by TreesFormer and TopTree over the input point cloud and the reference skeleton.}
    \vspace{-4mm}
\end{figure}

\subsection{Comparison to TreesFormer}
\label{sec:treesformer}
TreesFormer~\cite{grammatikaki-2026-treesformer} is the closest prior work, as this method also aims to reconstruct a tree skeleton from a single top-down view. Trees are represented as a parametric L-system string predicted autoregressively by a transformer conditioned on a digital surface model (DSM) point cloud and an orthophoto. We evaluate TreesFormer in two ways. First, we use their data and metrics; second, we use our data and metrics. This way, we judge neither method on a representation it was not designed for. Additional details on the released data, skeleton decoding, model adaptations, inference settings, and evaluation protocols are provided in Appendices~\ref{ssec:treesformer-data}--\ref{app:treesformer-metrics}.

\textbf{On the TreesFormer dataset.}
We train \name\ on the 2,120 training trees released with TreesFormer and evaluate it on the 500 test trees using their evaluation protocol, which reports the normalized Chamfer distance (NCD), $F_1$, and coverage (COV) against the tree's sampled surface point cloud. Both methods are stochastic, and we draw a single sample per tree for each method. Compared with our standard configuration for training \name, we lower the chain angle loss weight ($\lambda_{\mathrm{ang}} = 0.6$).
Table~\ref{tab:treesformer-theirs} shows TreesFormer results and adds \name.
In TreesFormer, foliage is rendered onto the skeleton before sampling, whereas \name\ is evaluated as a bare skeleton, which cannot reach the foliage points of the reference cloud.
The released reference skeletons achieve an $F_1$ of 0.65 and 62\,\% coverage under their protocol.
\name\ reaches an NCD of 0.13, the lowest value among the methods, an $F_1$ of 0.53, and a coverage of 49\,\%.
In the metric of their ablation study, which compares skeleton nodes with skeleton nodes and therefore does not depend on rendered foliage, \name\ achieves a Chamfer distance of 0.160 against 0.187 for TreesFormer.
NCD, $F_1$, and COV compare the predicted skeleton with the reference skeleton, but do not assess whether its branches go beyond the input point cloud or leave parts of it uncovered. A model can therefore score well by reproducing graph skeletons learned during training, even if it ignores the conditioning point cloud.
We add two measures that directly compare the predicted skeleton with the input cloud. Cloud coverage measures the fraction of input points within a distance $\tau$ of the skeleton, while spill measures the fraction of skeleton samples farther than $\tau$ from every input point. We compute both measures in the ground-plane projection. \name\ covers 92.1\,\% of the input cloud with 3.0\,\% spill, compared with 86.4\,\% coverage and 2.6\,\% spill for the reference skeletons.
\textbf{On our dataset.}
TreesFormer cannot represent a tree whose L-string exceeds its context window. To accommodate this constraint, we keep only trees in our dataset whose complete L-string fits into 1,024 tokens, leaving 3,837 training and 220 validation trees of maple, oak, and pine.
On these trees, we train TreesFormer with the provided code and hyperparameters and \name\ with the same configuration we used for the TreesFormer dataset. We then evaluate both against the reference skeleton (Table~\ref{tab:treesformer-ours}).
TreesFormer reaches an $F_1$ of 0.19 and a coverage of 18\,\%, explains 76.2\,\% of the input cloud with 19.3\,\% spill, and misses the tree height by 2.0~m at the median.
\name\ reaches an $F_1$ of 0.46 and a coverage of 47\,\%, explains 96\,\% of the cloud with 4.5\,\% spill, and has a median height error of 0.46~m (Fig.~\ref{fig:comparison-treesformer}).
The L-string representation does not explain the gap, since an L-string oracle of the reference skeleton reaches an $F_1$ of 0.93 under the same protocol.

\begin{table}[t]
\centering
\caption{Comparison on the TreesFormer test set (500 trees).
NCD, $F_1$, and COV follow the protocol of the TreesFormer paper, from which the rows of prior work are taken; TreesFormer is evaluated there with rendered foliage, \name\ as a bare skeleton. Cov.\ and Spill are our cloud coverage and spill.}
\label{tab:treesformer-theirs}
\scalebox{0.69}{
\hspace{-3mm}
\begin{tabular}{lccc|cc}
\hline
 & NCD$\downarrow$ & $F_1$$\uparrow$ & COV$\uparrow$ & Cov.$\uparrow$ & Spill$\downarrow$ \\
\hline
Tree D-Fusion~\cite{lee2024tree} & 0.66 & 0.01 & 16\% & -- & -- \\
SVDTree~\cite{li2024svdtree} & 0.31 & 0.58 & 72\% & -- & -- \\
Latent L-Systems~\cite{10.1145/3627101} & 0.33 & 0.57 & 44\% & -- & -- \\
TreeON~\cite{grammatikaki2026treeon} & 0.24 & 0.76 & \textbf{86\%} & -- & -- \\
TreesFormer, foliage~\cite{grammatikaki-2026-treesformer} & 0.21 & \textbf{0.81} & 75\% & -- & -- \\
\hline
Reference skeletons & 0.10 & 0.65 & 62\% & 86.4\% & 2.6\% \\
\name\ (ours) & \textbf{0.13} & 0.53 & 49\% & \textbf{92.1\%} & \textbf{3.0\%} \\
\hline
\end{tabular}
}
\hspace{-1mm}
\end{table}

\begin{table}[t]
\centering
\caption{TreesFormer and \name\ trained on the same 3,837 trees of our dataset, evaluated on the same 220 validation trees against the reference skeleton. Metrics as in Table~\ref{tab:treesformer-theirs}.}
\label{tab:treesformer-ours}
\small
\scalebox{0.98}{
\hspace{-4mm}
\begin{tabular}{lccc|cc}
\hline
 & NCD$\downarrow$ & $F_1$$\uparrow$ & COV$\uparrow$ & Cov.$\uparrow$ & Spill$\downarrow$ \\
\hline
Reference skeletons & -- & -- & -- & 99.6\% & 0.7\% \\
TreesFormer & 0.35 & 0.19 & 18\% & 76.2\% & 19.3\% \\
\name\ (ours) & \textbf{0.13} & \textbf{0.46} & \textbf{47\%} & \textbf{96.0\%} & \textbf{4.5\%} \\
\hline
\end{tabular}
\vspace{-2mm}
}
\end{table}

\subsection{Comparison to AdTree}
\label{sec:adtree}
We also compare \name\ with AdTree \cite{rs11182074}, a geometric reconstruction method that does not rely on machine learning. On the top-down point clouds for which \name\ was designed, \name\ produces skeletons that are substantially closer to the reference than those produced by AdTree.
However, AdTree was developed for complete point clouds of isolated trees.
To provide a fairer comparison, we therefore also evaluate both methods on complete point clouds, using a variant of \name\ adapted to this setting.
In this variant, latent vectors are anchored to points selected by farthest-point sampling, and each latent vector encodes its local neighborhood.
The model thus assembles the skeleton along the point cloud rather than processing the input through a fixed set of Perceiver latents.
We retrain this variant on complete point clouds of maple, oak, and pine trees, using 32,768 points per tree, and evaluate its predictions after the graph repair but without further post-processing such as smoothing. Du et al.\ evaluate AdTree solely by the mean distance from the input points to the reconstructed branch surface; we adopt the same metric as a measure of reconstruction accuracy. Because this metric rewards any skeleton that follows the input points, irrespective of its structural correctness, we additionally report the Chamfer distance, $F_1$ score, and height error with respect to the reference skeletons in our dataset. We also report an $F_1$ score for one-to-one matched branching nodes, which penalizes both missing and spurious branches. The adapted model, data preparation, AdTree output processing, and evaluation metrics are described in Appendices~\ref{ssec:adtree-adapted-model}--\ref{app:adtree-metrics}.

\begin{table}[t]
\centering
\caption{AdTree comparison, medians over trees. Reconstruction accuracy as defined by Du et al.~\cite{rs11182074} in cm; Chamfer distance in m; \(F_1\) within 25~cm; height error in m; \(F_1\) of matched branching nodes. Complete point clouds on all 404 maple, 412 oak, and 400 pine validation trees (mean of the per-species medians)  with 32,768 points each, top-down clouds on 150 validation trees of five species with 8,192 points each.}
\label{tab:adtree}
\scalebox{0.75}{
\hspace{-5mm}
\begin{tabular}{lccccc}
\hline
 & Rec.\ acc.$\downarrow$ & Chamfer$\downarrow$ & $F_1$@25$\uparrow$ & $\Delta H\downarrow$ & Br.\ $F_1\uparrow$ \\
\hline
\multicolumn{6}{l}{\emph{Complete clouds}} \\
Reference skeleton & 5.07 & 0 & 1 & 0 & 1 \\
AdTree & \textbf{5.95} & 0.080 & 0.957 & 0.21 & 0.116 \\
\name & 6.01 & \textbf{0.053} & \textbf{0.980} & \textbf{0.09} & \textbf{0.748} \\
\hline
\multicolumn{6}{l}{\emph{Top-down clouds}} \\
Reference skeleton & 58.8 & 0 & 1 & 0 & 1 \\
AdTree & \textbf{10.4} & 0.565 & 0.234 & 0.91 & 0.037 \\
\name & 63.6 & \textbf{0.358} & \textbf{0.472} & \textbf{0.30} & \textbf{0.118} \\
\hline
\end{tabular}
}
\vspace{-1mm}
\end{table}

\begin{figure}[t]
    \centering
    \includegraphics[width=1.0\linewidth]{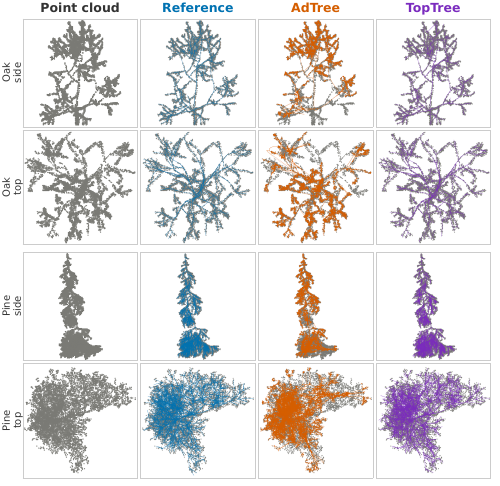}
    \vspace{-2mm}
    \caption{Reconstruction from a complete point cloud for an oak and a pine. AdTree~\cite{rs11182074} traces the leaf surface, whereas \name\ infers the skeleton beneath it.}
    \vspace{-2mm}
    \label{fig:complete_adtree}
\Description{Reconstructions by AdTree and TopTree from complete point clouds of an oak and a pine.}
\end{figure}

Table~\ref{tab:adtree} presents the results for both complete and top-down point clouds.
We report the results for individual species in Appendix~\ref{app:adtree-additional}.
For complete point clouds, we average the median reconstruction accuracy across the three species.
AdTree achieves 5.95~cm, \name\ achieves 6.01~cm, and the reference skeleton yields 5.07~cm.
When evaluated against the reference skeleton, \name\ reduces the Chamfer distance from 8.0~cm to 5.3~cm and the height error from 21~cm to 9~cm, while increasing the \(F_1\) from 0.96 to 0.98.
AdTree produces approximately twelve times as many branching nodes as the reference and achieves a branching \(F_1\) of 0.12, compared with 0.75 for \name. Figure~\ref{fig:complete_adtree} presents a qualitative comparison for one oak and one pine.

On top-down point clouds, \name\ achieves a lower Chamfer distance than AdTree for 118 of the 150 trees.
Across all 150 trees, \name\ reduces the median Chamfer distance from 57~cm to 36~cm and the median height error from 91~cm to 30~cm, while increasing the median \(F_1\) from 0.23 to 0.47.
AdTree achieves a median reconstruction accuracy of 10~cm, whereas \name\ reaches 64~cm.
The input points sample the canopy and have a median distance of 51~cm from the reference skeleton.
Consequently, the reconstruction accuracy metric favors branches near the points on the surface. Fig.~\ref{fig:adtree-topdown} shows AdTree following these points while \name\ generates plausible branching structures. We additionally compare with TreeStructor on complete point clouds in Appendix~\ref{app:treestructor}.

\subsection{Mask Comparison}
\label{sec:lai}
\begin{figure}[t]
    \centering
    \includegraphics[width=\linewidth]{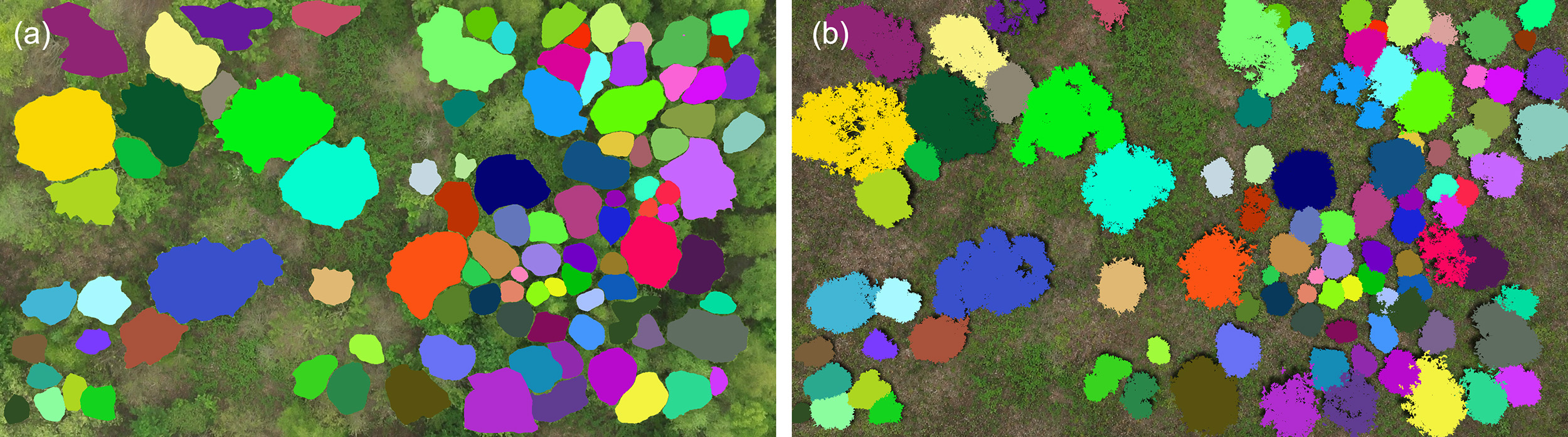}
    \vspace{-5mm}
    \caption{By computing the IoU, we validate how well the shape of the predicted SAM 3 masks (a) and the rendered masks (b) of our generated tree models match. For this scene the IoU is 0.5448.}
    \vspace{-6mm}
    \label{fig:iou}
\Description{Predicted SAM 3 masks and rendered masks of the generated tree models.}
\end{figure}

To validate our reconstructed scenes against the captured images, we compute the intersection over union (IoU) between the predicted masks and the rendered masks. The reconstructed trees are rendered from the same top-down viewpoint, with each tree assigned the same instance color as its corresponding predicted mask. This enables direct pixel-wise comparison for both the complete canopy and each individual tree instance, validating the per-tree fit between the predicted masks and generated trees as well as the overall scene. Fig.~\ref{fig:iou} shows an example of predicted masks and masks obtained from the reconstructed trees. Across the scenes shown in Fig.~\ref{fig:result-scene1}, we measure an average IoU of 0.61.

\section{Discussion and Limitations}

A key insight of our approach is that, although reconstructing an exact tree from a top-down view is fundamentally ill-posed, the global canopy shape and depth profile provide strong constraints on the dominant branching structure. By treating depth-derived point clouds as weak geometric priors, \name\ generates plausible branching structures through a learned distribution. This aligns well with the biological understanding that canopy shape reflects long-term self-organizing growth, while fine-scale branching and foliage are governed by more local and variable processes.

From an application perspective, our method targets scenarios where scale and availability of input data are more critical than per-tree geometric accuracy. In contrast to LiDAR-based approaches, which require point clouds that are more difficult to capture, our pipeline operates on inexpensive, widely available UAV and satellite imagery. This makes it particularly well suited for downstream tasks such as ecological simulation, urban planning, biomass estimation, or visual scene generation, where approximate yet structurally consistent tree models are sufficient.

Our approach relies on computer vision foundation models for instance segmentation and monocular depth estimation. While these models show unprecedented performance across a variety of scenes, they often struggle with top-down canopy images because of tree occlusion, varying lighting conditions, and unusual canopy textures. Furthermore, our graph-generative model is trained solely on procedurally generated synthetic tree models, which introduces a domain gap that may reduce fidelity for uncommon species or growth patterns. Our experiments cover only a limited set of tree species and do not model biological factors, which can affect branching structure. It is expected that performance degrades with low-resolution imagery, high flight altitudes, or dense canopy overlap. Finally, our method does not capture temporal dynamics because it operates only on single images.

\section{Conclusion and Future Work}

We presented \name, a framework for approximately reconstructing 3D tree models from single top-down RGB images. By combining foundation models for instance segmentation and monocular depth estimation with a graph-generative network and procedural modeling, our method enables generating large numbers of structurally consistent tree models from inexpensive and widely available aerial imagery.
A central result of our work is that detailed tree models can be generated from widely available aerial imagery without requiring ground-level scans or complete point-cloud observations. By learning a distribution over skeletal graphs, the method accommodates the ambiguity inherent in top-down reconstruction: different branching structures may explain the same visible crown, yet the generated trees can remain consistent with the observed canopy geometry.
Overall, our work shows that combining lightweight geometric abstractions with learning-based and procedural techniques is a promising direction for scalable vegetation modeling from minimal input data.
Improving vegetation-specific segmentation and depth estimation, reducing the gap between synthetic and real trees, and extending the range of species and growth conditions offer important directions for future work.

\begin{acks}
This work was supported in part by the U.S. National Science Foundation under awards No. 2412928, 2506783 and 2417510. Any opinions, findings, and conclusions or recommendations expressed in this material are those of the author(s) and do not necessarily reflect those of the National Science Foundation.

This work is based upon efforts supported by the USDA-NIFA grants 2024-67021-42879 ``Improving Forest Management Through Automated Measurement of Tree Geometry'' and 2023-08563 ``Optimizing soybean canopy architecture for efficient light and water use under climate change''. The views and conclusions contained herein are those of the authors and should not be interpreted as representing the official policies, either expressed or implied, of the U.S. Government or NRCS. The U.S. Government is authorized to reproduce and distribute reprints for governmental purposes notwithstanding any copyright annotation therein.

This work was supported by the Ministry of Education, Youth and Sports of the Czech Republic (INTER-EXCELLENCE, INTER-ACTION; LUAUS26002).

This work is supported by ERC grant \#101170158 - WildfireTwins.
\end{acks}

\bibliographystyle{ACM-Reference-Format}
\bibliography{main}

@String{Computing = "Computing" }

@String{Computer = "{IEEE} Computer" }

@String{Springer = "Springer-Verlag" }

@String(CVPR= {IEEE Conf. Comput. Vis. Pattern Recog.})

@String(ICCV= {Int. Conf. Comput. Vis.})

@String(ECCV= {Eur. Conf. Comput. Vis.})

@String(TOG= {ACM Trans. Graph.})

@String(TVCG  = {IEEE Trans. Vis. Comput. Graph.})

@String(ICLR = {Int. Conf. Learn. Represent.})

@String(CGF  = {Comput. Graph. Forum})

@String(CVPR  = {CVPR})

@String(ICCV  = {ICCV})

@String(ECCV  = {ECCV})

@String(TOG   = {ACM TOG})

@String(TVCG  = {IEEE TVCG})

@String(ICLR  = {ICLR})

@article{Li:2021:SingleImageReconstruction,
  numpages = {15},
  author    = {B. Li and J. Ka{\l}u{\.z}ny and J. Klein and D. L.~Michels and W. Pa{\l}ubicki and B. Benes and S. Pirk},
  title     = {Learning to Reconstruct Botanical Trees from Single Images},
  journal   = {ACM Transactions on Graphics},
  year      = {2021},
  month     = {12},
  volume    = {40},
  number    = {6},
  articleno = {231},
  publisher = {ACM},
  address   = {New York, NY, USA}
}

@article{Liu2021ToG,
  numpages = {16},
  author = {Liu, Y. and Guo, J. and Benes, B. and Deussen, O. and Zhang, X. and Huang, H.},
  title = {TreePartNet: Neural Decomposition of Point Clouds for 3D Tree Reconstruction},
  journal = {ACM TOG},
  year = {2021},
  month = dec,
  volume = {40},
  number = {6},
  articleno = {232},
  publisher = {ACM},
  address = {New York, NY, USA},
}

@article {CGF:CGF12282,
  volume = {33},
  number = {6},
  pages = {118--131},
author   = {Stava, O. and Pirk, S. and Kratt, J. and Chen, B. and M\v{e}ch, R. 
            and Deussen, O. and Benes, B.},
title    = {Inverse Procedural Modelling of Trees},
journal  = {Computer Graphics Forum},
issn     = {1467-8659},
year     = {2014},
}

@article{10.1145/1531326.1531364,
author = {Palubicki, W. and Horel, K. and Longay, S. and Runions, A. and Lane, B. and M\v{e}ch, R. and Prusinkiewicz, P.},
title = {Self-Organizing Tree Models for Image Synthesis},
year = {2009},
issue_date = {August 2009},
publisher = {ACM},
address = {New York, NY, USA},
volume = {28},
number = {3},
issn = {0730-0301},
journal = {ACM Trans. Graph.},
month = {jul},
articleno = {58},
numpages = {10}
}

@inproceedings{10.5555/2331067.2331083,
  publisher = {Eurographics Association},
  address = {Aire-la-Ville, Switzerland},
author = {Longay, S. and Runions, A. and Boudon, F. and Prusinkiewicz, P.},
title = {TreeSketch: Interactive Procedural Modeling of Trees on a Tablet},
year = {2012},
booktitle = {SBIM},
pages = {107–120},
numpages = {14}
}

@inproceedings{10.1145/1964921.1964948,
  publisher = {ACM},
  address = {New York, NY, USA},
author = {Livny, Y. and Pirk, S. and Cheng, Z. and Yan, F. and Deussen, O. and Cohen-Or, D. and Chen, B.},
title = {Texture-Lobes for Tree Modelling},
year = {2011},
isbn = {9781450309431},
booktitle = {ACM SIGGRAPH 2011 Papers},
articleno = {53},
numpages = {10},
series = {SIGGRAPH '11}
}

@Book{Pwp90BOOK,
  address = {New York, NY, USA},
  Title                    = {The Algorithmic Beauty of Plants},
  Author                   = {Prusinkiewicz, P. and Lindenmayer, Aristid},
  Publisher                = {Springer-Verlag New York, Inc.},
  Year                     = {1990},
  ISBN                     = {0-387-97297-8}
}

@Article{Aono:CGaA:84,
  Title                    = {Botanical Tree Image Generation},
  Author                   = {Aono, M. and Kunii, T.L.},
  Journal                  = {IEEE Comput. Graph. Appl.},
  Year                     = {1984},
  Pages                    = {10--34},
  Volume                   = {4(5)}
}

@Article{Oppenheimer:86,
  Title                    = {Real time design and animation of fractal plants and trees},
  Author                   = {P. E. Oppenheimer},
  Journal                  = {Proc. of SIGGRAPH},
  Year                     = {1986},
  Number                   = {4},
  Pages                    = {55--64},
  Volume                   = {20},
  ISSN                     = {0097-8930},
  Publisher                = {ACM}
}

@InProceedings{Smith:SIGG84,
  address = {New York, NY, USA},
  Title                    = {Plants, fractals, and formal languages},
  Author                   = {A. R. Smith},
  Booktitle                = {Proc. of SIGGRAPH},
  Year                     = {1984},
  Pages                    = {1--10},
  Publisher                = {ACM Press}
}

@article{Hadrich:2017:IMA:3128975.3128982,
 author = {H\"{a}drich, T. and Benes, B. and Deussen, O. and Pirk, S.},
 title = {Interactive Modeling and Authoring of Climbing Plants},
 journal = {CGF},
  volume = {36},
 number = {2},
 month = may,
 year = {2017},
 issn = {0167-7055},
 pages = {49--61},
 numpages = {13},
  acmid = {3128982},
 publisher = {The Eurographs Association \&\#38; John Wiley \&\#38; Sons, Ltd.},
 address = {Chichester, UK},
}

@Article{NeubertTreeParticle07,
  numpages = {8},
 author = {Neubert, B. and Franken, T. and Deussen, O.},
 title = {Approximate Image-based Tree-modeling Using Particle Flows},
 journal = TOG,
 issue_date = {July 2007},
 volume = {26},
 number = {3},
 year = {2007},
 issn = {0730-0301},
 articleno = {88},
 acmid = {1276487},
 publisher = {ACM},
 address = {New York, NY, USA},
}

@article{Tan:2008:SIT:1409060.1409061,
 author = {Tan, P. and Fang, T. and Xiao, J. and Zhao, P. and Quan, L.},
 title = {Single Image Tree Modeling},
 journal = TOG,
 issue_date = {December 2008},
 volume = {27},
 number = {5},
 year = {2008},
 issn = {0730-0301},
 pages = {108:1--108:7},
 articleno = {108},
 numpages = {7},
 acmid = {1409061},
 publisher = {ACM},
 address = {New York, NY, USA},
}

@article{10.1145/1141911.1141929,
author = {Quan, L. and Tan, P. and Zeng, G. and Yuan, L. and Wang, J. and Kang, S. B.},
title = {Image-Based Plant Modeling},
year = {2006},
publisher = {ACM},
volume = {25},
number = {3},
issn = {0730-0301},
journal = TOG,
pages = {599–604},
numpages = {6}
}

@Article{Drettakis04,
  Title                    = {Volumetric reconstruction and interactive rendering of trees from photographs},
  Author                   = {Reche-Martinez, A. and Martin, I. and Drettakis, G.},
  Journal                  = TOG,
  Year                     = {2004},
  Number                   = {3},
  Pages                    = {720--727},
  Volume                   = {23}
}

@Article{Xu07,
  Title                    = {Knowledge and heuristic-based modeling of laser-scanned trees},
  Author                   = {Xu, H. and Gossett, N. and Chen, B.},
  Journal                  = TOG,
  Year                     = {2007},
  Number                   = {4},
  Pages                    = {Article 19, 13 pages},
  Volume                   = {26}
}

@article{Bradley:2013:IRS:2461912.2461952,
  numpages = {10},
 author = {Bradley, D. and Nowrouzezahrai, D. and Beardsley, P.},
 title = {Image-based Reconstruction and Synthesis of Dense Foliage},
 journal = TOG,
 volume = {32},
 number = {4},
 year = {2013},
 issn = {0730-0301},
 articleno = {74},
 acmid = {2461952},
 publisher = {ACM},
}

@article{10.1145/2508363.2508368,
  numpages = {10},
author = {Li, Y. and Fan, X. and Mitra, N. J. and Chamovitz, D. and Cohen-Or, D. and Chen, B.},
title = {Analyzing Growing Plants from 4D Point Cloud Data},
year = {2013},
issue_date = {November 2013},
publisher = {ACM},
volume = {32},
number = {6},
issn = {0730-0301},
journal = TOG,
articleno = {157}
}

@article{Argudo:2016:SRR:2949067.2949098,
 author = {Argudo, O. and Chica, A. and Andujar, C.},
 title = {Single-picture Reconstruction and Rendering of Trees for Plausible Vegetation Synthesis},
 journal = {Comput. Graph.},
 issue_date = {June 2016},
 volume = {57},
 number = {C},
  year = {2016},
 issn = {0097-8493},
 pages = {55--67},
 numpages = {13},
 acmid = {2949098},
 publisher = {Pergamon Press, Inc.},
 address = {Elmsford, NY, USA},
}

@article{10.1145/3394105,
author = {Guo, J. and Jiang, H. and Benes, B. and Deussen, O. and Zhang, X. and Lischinski, D. and Huang, H.},
title = {Inverse Procedural Modeling of Branching Structures by Inferring L-Systems},
year = {2020},
issue_date = {September 2020},
publisher = {ACM},
volume = {39},
number = {5},
issn = {0730-0301},
journal = TOG,
month = jun,
articleno = {155},
numpages = {13}
}

@Article{Pirk:2014:WTC:2661229.2661252,
  numpages = {11},
  Title                    = {Windy Trees: Computing Stress Response for Developmental Tree Models},
  Author                   = {Pirk, S. and Niese, T. and H\"{a}drich, T. and Benes, B. and Deussen, O.},
  Journal                  = TOG,
  Year                     = {2014},
  Number                   = {6},
  Volume                   = {33},
  Acmid                    = {2661252},
  Articleno                = {204},
  ISSN                     = {0730-0301},
  Publisher                = {ACM},
}

@ARTICLE{7836345,
  author={E. {Quigley} and Y. {Yu} and J. {Huang} and W. {Lin} and R. {Fedkiw}},
  journal=TVCG, 
  title={Real-Time Interactive Tree Animation}, 
  year={2018},
  volume={24},
  number={5},
  pages={1717-1727},
}

@Article{rs11182074,
  pages = {2074},
AUTHOR = {Du, S. and Lindenbergh, R. and Ledoux, H. and Stoter, J. and Nan, L.},
TITLE = {AdTree: Accurate, Detailed, and Automatic Modelling of Laser-Scanned Trees},
JOURNAL = {Remote Sensing},
VOLUME = {11},
YEAR = {2019},
NUMBER = {18},
ARTICLE-NUMBER = {2074},
ISSN = {2072-4292},
}

@conference{zuffi_eccv2024_awol,
  pages = {1--19},
  publisher = {Springer},
  address = {Cham, Switzerland},
  title = {AWOL: Analysis WithOut synthesis using Language},
  author = {Zuffi, S. and Black, M. J.},
  booktitle = {ECCV},
  month = oct,
  year = {2024},
  doi = {},
  month_numeric = {10}
}

@inproceedings{169c010193e94b6a9e6b161a6bb3957b,
  booktitle = {CVPR},
  publisher = {IEEE},
  address = {Piscataway, NJ, USA},
title = "MeshGPT: Generating Triangle Meshes with Decoder-Only Transformers",
author = "Y. Siddiqui and A. Alliegro and A. Artemov and T. Tommasi and D. Sirigatti and V. Rosov and A. Dai and M. Nie{\ss}ner",
year = "2024",
language = "English",
pages = "19615--19625",
}

@inproceedings{10.1145/218380.218427,
  publisher = {ACM},
  address = {New York, NY, USA},
author = {Weber, J. and Penn, J.},
title = {Creation and rendering of realistic trees},
year = {1995},
isbn = {0897917014},
booktitle = {Proceedings of the 22nd Annual Conference on Computer Graphics and Interactive Techniques},
pages = {119–128},
numpages = {10},
series = {SIGGRAPH '95}
}

@article{LINDENMAYER1968300,
title = {Mathematical models for cellular interactions in development II. Simple and branching filaments with two-sided inputs},
journal = {Journal of Theoretical Biology},
volume = {18},
number = {3},
pages = {300-315},
year = {1968},
issn = {0022-5193},
author = {A. Lindenmayer},
}

@inproceedings{10.1145/237170.237279,
  publisher = {ACM},
  address = {New York, NY, USA},
author = {M\v{e}ch, R. and Prusinkiewicz, P.},
title = {Visual Models of Plants Interacting with Their Environment},
year = {1996},
isbn = {0897917464},
booktitle = {SIGGRAPH},
pages = {397–410},
numpages = {14},
series = {}
}

@misc{Karwowski2004TheLP,
  howpublished = {In Proceedings of the 4th International Workshop on Functional-Structural Plant Models, 403--405},
  title={The L-system-based plant-modeling environment L-studio 4.0},
  author={R. Karwowski and P. Prusinkiewicz},
  year={2004},
}

@article{dereffye1988,
author = {De Reffye, P. and Edelin, C. and Françon, J. and Jaeger, M. and Puech, C.},
year = {1988},
month = {08},
pages = {151-158},
title = {Plant Models Faithful to Botanical Structure and Development},
volume = {22},
isbn = {0-89791-275-6},
journal = {ACM SIGGRAPH Computer Graphics},
}

@article{Pirk:2017:IWC:3130800.3130814,
 author = {Pirk, S. and Jarz\k{a}bek, M. and H\"{a}drich, T. and Michels, D. L. and Palubicki, W.},
 title = {Interactive Wood Combustion for Botanical Tree Models},
 journal = {ACM Trans. Graph.},
 volume = {36},
 number = {6},
 month = nov,
 year = {2017},
 issn = {0730-0301},
 pages = {197:1--197:12},
 articleno = {197},
 numpages = {12},
 acmid = {3130814},
 publisher = {ACM},
 address = {New York, NY, USA},
}

@article{10.1109/TVCG.2023.3307887,
author = {Zhou, X. and Li, B. and Benes, B. and Fei, S. and Pirk, S.},
title = {DeepTree: Modeling Trees With Situated Latents},
year = {2023},
issue_date = {Aug. 2024},
publisher = {IEEE Educational Activities Department},
address = {USA},
journal = TVCG,
volume = {30},
number = {8},
issn = {1077-2626},
month = aug,
pages = {5795–5809},
numpages = {15}
}

@article{10.1145/3592145,
author = {Li, B. and Klein, J. and Michels, D. L. and Benes, B. and Pirk, S. and Pa\l{}ubicki, W.},
title = {Rhizomorph: The Coordinated Function of Shoots and Roots},
year = {2023},
issue_date = {August 2023},
publisher = {Association for Computing Machinery},
address = {New York, NY, USA},
volume = {42},
number = {4},
issn = {0730-0301},
journal = {ACM Trans. Graph.},
month = jul,
articleno = {59},
numpages = {16}
}

@Article{Pirk:2012:CAM:2366145.2366188,
  numpages = {10},
  Title                    = {Capturing and animating the morphogenesis of polygonal tree models},
  Author                   = {Pirk, S. and Niese, T. and Deussen, O. and Neubert, B.},
  Journal                  = TOG,
  Year                     = {2012},
  Number                   = {6},
  Volume                   = {31},

  Acmid                    = {2366188},
  Articleno                = {169},
  ISSN                     = {0730-0301},
  Publisher                = {ACM},  
}

@article{10.1145/3627101,
author = {Lee, J. J. and Li, B. and Benes, B.},
title = {Latent L-systems: Transformer-based Tree Generator},
year = {2023},
issue_date = {February 2024},
publisher = {Association for Computing Machinery},
address = {New York, NY, USA},
volume = {43},
number = {1},
issn = {0730-0301},
journal = {ACM Trans. Graph.},
month = nov,
articleno = {7},
numpages = {16}
}

@article{FAN2022109211,
title = {Plot-level reconstruction of 3D tree models for aboveground biomass estimation},
journal = {Ecological Indicators},
volume = {142},
pages = {109211},
year = {2022},
issn = {1470-160X},
author = {G. Fan and Z. Xu and J. Wang and L. Nan and H. Xiao and Z. Xin and F. Chen},
}

@article{TANG2024103903,
title = {TreeNet3D: A large scale tree benchmark for 3D tree modeling, carbon storage estimation and tree segmentation},
journal = {International Journal of Applied Earth Observation and Geoinformation},
volume = {130},
pages = {103903},
year = {2024},
issn = {1569-8432},
author = {S. Tang and Z. Ao and Y. Li and H. Huang and L. Xie and R. Wang and W. Wang and R. Guo},
}

@misc{chen2024meshanything,
      title={MeshAnything: Artist-Created Mesh Generation with Autoregressive Transformers},
      author={Y. Chen and T. He and D. Huang and W. Ye and S. Chen and J. Tang and X. Chen and Z. Cai and L. Yang and G. Yu and G. Lin and C. Zhang},
      year={2024},
}

@inproceedings{10.5555/3524938.3525607,
  journal = {Proceedings of Machine Learning Research},
  volume = {119},
  pages = {7220--7229},
author = {Nash, C. and Ganin, Y. and Eslami, S. M. A. and Battaglia, P. W.},
title = {PolyGen: an autoregressive generative model of 3D meshes},
year = {2020},
booktitle = {ICML},
}

@inproceedings{Firoze23CVPR,
  publisher = {IEEE},
  address = {Piscataway, NJ, USA},
  author = {Firoze, A. and Wingren, C. and Yeh, R.  A. and Benes, B. and Aliaga, D.},
  title = {Tree Instance Segmentation With Temporal Contour Graph},
  booktitle = {CVPR},
  month = jun,
  year = {2023},
  pages = {2193-2202}
}

@inproceedings{marks2025iccv,
  pages = {27607--27617},
  publisher = {IEEE},
  address = {Piscataway, NJ, USA},
author = {E. Marks and L. Nunes and F. Magistri and M. Sodano and R. Marcuzzi and L. Zimmermann and J. Behley and C. Stachniss},
title = {Tree Skeletonization from 3D Point Clouds by Denoising Diffusion},
booktitle = {ICCV},
year = {2025},
}

@inproceedings{wimbauer2025anycam,
  publisher = {IEEE},
  address = {Piscataway, NJ, USA},
  title        = {AnyCam: Learning to Recover Camera Poses and Intrinsics from Casual Videos},
  author       = {Wimbauer, F. and Chen, W. and Muhle, D. and Rupprecht, C. and Cremers, D.},
  booktitle    = {CVPR},
  year         = {2025},
  pages        = {16717--16727},
}

@misc{lin2025meshripple,
  howpublished = {arXiv preprint arXiv:2512.07514},
  title         = {MeshRipple: Structured Autoregressive Generation of Artist-Meshes},
  author        = {Lin, J. and Long, H. and Guo, H. and Zhang, J. and Yang, J. and Guo, T. and Yang, Y. and Li, J. and Zhang, W. and Nie{\ss}ner, M. and Yang, W.},
  year          = {2025},  
}

@misc{zhang2025procgen3d,
  howpublished = {arXiv preprint arXiv:2511.07142},
  title         = {ProcGen3D: Learning Neural Procedural Graph Representations for Image-to-3D Reconstruction},
  author        = {Zhang, X. and Gao, D. and Li, N. and Dai, A.},
  year          = {2025},
}

@misc{carion2025sam3,
  howpublished = {arXiv preprint arXiv:2511.16719},
  title         = {{SAM 3}: Segment Anything with Concepts},
  author        = {Carion, Nicolas and Gustafson, Laura and Hu, Yuan-Ting
                   and Debnath, Shoubhik and Hu, Ronghang and Suris, Didac
                   and Ryali, Chaitanya and Alwala, Kalyan Vasudev
                   and Khedr, Haitham and Huang, Andrew and Lei, Jie
                   and Ma, Tengyu and Guo, Baishan and Kalla, Arpit
                   and Marks, Markus and Greer, Joseph and Wang, Meng
                   and Sun, Peize and R{\"a}dle, Roman
                   and Afouras, Triantafyllos and Mavroudi, Effrosyni
                   and Xu, Katherine and Wu, Tsung-Han and Zhou, Yu
                   and Momeni, Liliane and Hazra, Rishi
                   and Ding, Shuangrui and Vaze, Sagar
                   and Porcher, Francois and Li, Feng and Li, Siyuan
                   and Kamath, Aishwarya and Cheng, Ho Kei
                   and Doll{\'a}r, Piotr and Ravi, Nikhila
                   and Saenko, Kate and Zhang, Pengchuan
                   and Feichtenhofer, Christoph},
  year          = {2025},
}

@inproceedings{qi2017pointnet,
  publisher = {IEEE},
  address = {Piscataway, NJ, USA},
  author    = {Qi, Charles R. and Su, Hao and Mo, Kaichun
               and Guibas, Leonidas J.},
  title     = {{PointNet}: Deep Learning on Point Sets for 3D
               Classification and Segmentation},
  booktitle = {CVPR},
  pages     = {652--660},
  year      = {2017}
}

@inproceedings{li2024svdtree,
  publisher = {IEEE},
  address = {Piscataway, NJ, USA},
  title={{SVDTree}: Semantic voxel diffusion for single image tree reconstruction},
  author={Li, Yuan and Liu, Zhihao and Benes, Bedrich and Zhang, Xiaopeng and Guo, Jianwei},
  booktitle={CVPR},
  pages={4692--4702},
  year={2024},
}

@inproceedings{liu2025treeformer,
  publisher = {IEEE},
  address = {Piscataway, NJ, USA},
  title={TreeFormer: Single-view plant skeleton estimation via tree-constrained graph generation},
  author={Liu, Xinpeng and Santo, Hiroaki and Toda, Yosuke and Okura, Fumio},
  booktitle={WACV},
  pages={8165--8175},
  year={2025},
}

@inproceedings{dobbs2023smart,
  publisher = {Springer},
  address = {Cham, Switzerland},
  title={Smart-tree: Neural medial axis approximation of point clouds for 3d tree skeletonization},
  author={Dobbs, Harry and Batchelor, Oliver and Green, Richard and Atlas, James},
  booktitle={IbPRIA},
  pages={351--362},
  year={2023},
}

@article{cardenas2022reconstruction,
  title={Reconstruction of tree branching structures from UAV-LiDAR data},
  author={C{\'a}rdenas, Jos{\'e} L and L{\'o}pez, Alfonso and Ogayar, Carlos J and Feito, Francisco R and Jurado, Juan M},
  journal={Frontiers in Environmental Science},
  volume={10},
  pages={960083},
  year={2022},
  publisher={Frontiers Media SA}
}

@inproceedings{wang2025autoregressive,
  publisher = {ACM},
  address = {New York, NY, USA},
  title={Autoregressive generation of static and growing trees},
  author={Wang, Hanxiao and Zhang, Biao and Klein, Jonathan and Michels, Dominik L and Yan, Dong-Ming and Wonka, Peter},
  booktitle={Proceedings of the SIGGRAPH Asia 2025 Conference Papers},
  pages={1--12},
  year={2025}
}

@misc{bochkovskiy2025depth,
  howpublished = {In ICLR, 75602--75637},
  title={{Depth Pro}: Sharp monocular metric depth in less than a second},
  author={Bochkovskiy, Alexey and Delaunoy, Ama{\"e}l and Germain, Hugo and Santos, Marcel and Zhou, Yichao and Richter, Stephan and Koltun, Vladlen},
  year={2025}
}

@inproceedings{jaegle2021perceiver,
  journal = {Proceedings of Machine Learning Research},
  volume = {139},
  title={Perceiver: General perception with iterative attention},
  author={Jaegle, Andrew and Gimeno, Felix and Brock, Andy and Vinyals, Oriol and Zisserman, Andrew and Carreira, Joao},
  booktitle={International conference on machine learning},
  pages={4651--4664},
  year={2021},
}

@InProceedings{Li_2026_CVPR,
  publisher = {IEEE},
  address = {Piscataway, NJ, USA},
    author    = {Li, Weiyu and Toisoul, Antoine and Monnier, Tom and Shapovalov, Roman and Ranjan, Rakesh and Tan, Ping and Vedaldi, Andrea},
    title     = {MeshFlow: Efficient Artistic Mesh Generation via MeshVAE and Flow-based Diffusion Transformer},
    booktitle = {CVPR},
    month     = {June},
    year      = {2026},
    pages     = {5849-5858}
}

@misc{lipman2022flow,
  howpublished = {arXiv preprint arXiv:2210.02747},
  title={Flow matching for generative modeling},
  author={Lipman, Yaron and Chen, Ricky TQ and Ben-Hamu, Heli and Nickel, Maximilian and Le, Matt},
  year={2022}
}

@misc{ho2022classifier,
  howpublished = {arXiv preprint arXiv:2207.12598},
  title={Classifier-free diffusion guidance},
  author={Ho, Jonathan and Salimans, Tim},
  year={2022}
}

@inproceedings{peebles2023scalable,
  publisher = {IEEE},
  address = {Piscataway, NJ, USA},
  title={Scalable diffusion models with transformers},
  author={Peebles, William and Xie, Saining},
  booktitle={ICCV},
  pages={4172--4182},
  year={2023},
}

@inproceedings{lee2024tree,
  publisher = {Springer},
  address = {Cham, Switzerland},
  title={{Tree-D Fusion}: Simulation-ready tree dataset from single images with diffusion priors},
  author={Lee, Jae Joong and Li, Bosheng and Beery, Sara and Huang, Jonathan and Fei, Songlin and Yeh, Raymond A and Benes, Bedrich},
  booktitle={ECCV},
  pages={439--460},
  year={2024},
}

@article{grammatikaki2026treeon,
  volume = {45},
  number = {2},
  pages = {e70366},
  title={TreeON: Reconstructing 3D tree point clouds from orthophotos and heightmaps},
  author={Grammatikaki, Angeliki and Eschner, Johannes and Hermosilla, Pedro and Argudo, Oscar and Waldner, Manuela},
  journal={Computer Graphics Forum},
  year={2026},
}

@misc{grammatikaki-2026-treesformer,
  howpublished = {In Computer Graphics \& Visual Computing (CGVC) 2026. The Eurographics Association, 1--10},
  title =      "TreesFormer: Multimodal Grammar-Based 3D Tree Reconstruction
               from Sparse Geodata",
  author =     "Angeliki Grammatikaki and Milena Vuckovic and Manuela
               Waldner",
  year =       "2026",
  month =      apr,
  isbn =       "978-3-03868-319-3",
}

@article{XU2024104074,
title = {Accelerated forest modeling from tree canopy point clouds via deep learning},
journal = {International Journal of Applied Earth Observation and Geoinformation},
volume = {132},
pages = {104074},
year = {2024},
issn = {1569-8432},
author = {Jiabo Xu and Zhili Zhang and Xiangyun Hu and Tao Ke},
}

@ARTICLE{10950450,
  volume = {63},
  pages = {1--19},
        author={Zhou, Xiaochen and Li, Bosheng and Benes, Bedrich and Habib, Ayman and Fei, Songlin and Shao, Jinyuan and Pirk, Sören},
        journal={IEEE Transactions on Geoscience and Remote Sensing}, 
        title={TreeStructor: Forest Reconstruction with Neural Ranking}, 
        year={2025},
}

\clearpage
\appendix
\section{Data Representation and Normalization}
\label{sec:supp-data-representation}

\subsection{Training and Validation Split}
\label{ssec:appendix-data-split}
Of the 50,000 synthesized trees, we keep every tree whose endpoint graph has at most 6,000 nodes, and we split the remainder per species into 95 percent training and 5 percent validation trees. Table~\ref{tab:data-split} lists the results. The node cap applies most strongly to birch, which has the most segments per tree and retains less than a quarter of its instances, so birch is the smallest species in training and in evaluations using the full
five-species validation split.

\begin{table}[t]
\centering
\caption{Trees per species after the node cap, out of 10,000 synthesized instances each.}
\label{tab:data-split}
\begin{tabular}{lrrrr}
\hline
Species & Train & Val & Total & Retained \\
\hline
Birch    & 2,170 & 108 & 2,278 & 22.8\% \\
Maple    & 7,540 & 399 & 7,939 & 79.4\% \\
Oak      & 8,022 & 403 & 8,425 & 84.3\% \\
Pine     & 7,078 & 368 & 7,446 & 74.5\% \\
Poplar   & 6,722 & 356 & 7,078 & 70.8\% \\
\hline
All      & 31,532 & 1,634 & 33,166 & 66.3\% \\
\hline
\end{tabular}
\end{table}

\subsection{Endpoint Graph Construction}
\label{ssec:appendix-graph-construction}

We build the endpoint graph from the corrected segment hierarchy described in Sec.~\ref{sec:implementation}. Each segment contributes its endpoint as one node, and the start point of the root segment becomes node 0. A skeleton with \(S\) segments yields \(S+1\) nodes,
\begin{equation}
\label{eq:endpoint-node-construction}
\mathbf{p}_0=\mathbf{s}^{\mathrm{start}}_0,
\qquad
\mathbf{p}_{i+1}=\mathbf{s}^{\mathrm{start}}_i+\mathbf{v}_i.
\end{equation}

Node 0 has the start radius of the root segment, and node \(i+1\) has the end radius of segment \(i\). Parent pointers follow from the segment hierarchy, shifted by one for the root node. With \(q(i)\) the parent segment of segment \(i\) and \(q(i)=-1\) for the root,
\begin{equation}
\label{eq:endpoint-parent-pointer}
\pi(i+1)=
\begin{cases}
0, & q(i)=-1,\\
q(i)+1, & q(i)\geq 0.
\end{cases}
\end{equation}

We verify that the start point of every non-root segment coincides with the endpoint of its parent within \(10^{-4}\) normalized units, that exactly one root exists, that \(\pi(i)<i\) holds for all remaining nodes, and that all node positions are unique. All trees in the dataset satisfy these conditions.

\subsection{Coordinate Normalization}
\label{ssec:appendix-normalization}

We normalize in two steps: a global translation and uniform scaling shared by all trees, followed by an attribute-wise standardization for the final five-species model with at most 6,000 graph nodes and 256 point cloud latents. We apply the same global spatial transform to the point cloud and the tree's endpoint graph, preserving their relative alignment.

For the first step, let \(Q_t\) be the union of the point cloud coordinates and all segment endpoints of tree \(t\). Over the \(T\) trees of the initial training partition, we compute one offset and one scale,

\begin{equation}
\label{eq:global-coordinate-normalization}
\begin{aligned}
\boldsymbol{\mu}_{\mathrm{global}}
&= \frac{1}{T}\sum_{t=1}^{T}
   \operatorname{centroid}(Q_t), \\[4pt]
\alpha
&= \Biggl(
   \frac{1}{T}\sum_{t=1}^{T}
   \max_{d\in\{1,2,3\}} \\
&\qquad \Bigl[
   \max Q_t^{(d)}-\min Q_t^{(d)}
   \Bigr]
   \Biggr)^{-1},
\end{aligned}
\end{equation}

and map every spatial point as \(\widetilde{\mathbf{x}}=(\mathbf{x}-\boldsymbol{\mu}_{\mathrm{global}})\alpha\). From the 47,500 trees in the complete five-species training partition, we obtain \(\boldsymbol{\mu}_{\mathrm{global}}=(0.00014,8.06453,-0.00657)\) and \(\alpha=0.07520888\); one normalized unit corresponds to 1329.63~cm. Segment displacements and radii are differences rather than positions, so we scale them by \(\alpha\) without applying the offset.

In the second step, we standardize each coordinate axis with the training mean and standard deviation,
\begin{equation}
\label{eq:coordinate-standardization}
\overline{\mathbf{p}}_i=
\frac{\widetilde{\mathbf{p}}_i-\boldsymbol{\mu}_{p}}{\boldsymbol{\sigma}_{p}}.
\end{equation}
For the 31,532 retained training trees of the five-species, 6,000-node subset, the resulting position statistics are \(\boldsymbol{\mu}_{p}=(-0.00032,-0.19943,0.00153)\) and \(\boldsymbol{\sigma}_{p}=(0.13505,0.23291,0.13412)\). We clip the logarithmic radius to \([-4.08763,-1.87064]\) and standardize it with mean \(-3.82414\) and standard deviation \(0.41336\). We estimate these floating-point moments on every fourth training tree. In contrast, the maximum node count is measured exhaustively over all 31,532 training and 1,634 validation trees. The largest retained graph has 6,000 nodes; adding 64 padding slots gives \(N_{\max}=6,064\), which is divisible by the merge factor of eight.

\section{Stage~1: Continuous Skeletal Graph Autoencoder}
\label{sec:appendix-stage1}

\subsection{Architecture}
\label{ssec:appendix-stage1-architecture}

For each node \(i\), the encoder receives the standardized position \(\overline{\mathbf{p}}_i\), the parent-relative offset \(\overline{\mathbf{p}}_i-\overline{\mathbf{p}}_{\pi(i)}\), and the standardized logarithmic radius. The root and padding-slot offsets are zero. We expand every scalar with 16 Fourier frequency bands and project the concatenated features linearly to dimension 256.

We merge groups of eight adjacent node embeddings by concatenation and project each group back to dimension 256, reducing 6,064 node slots to \(m=758\) latent vectors. The merged tokens attend to the full node sequence and pass through six transformer encoder layers with eight heads. Two linear heads output the posterior mean \(\boldsymbol{\mu}\in\mathbb{R}^{758\times32}\) and log variance
\(\log\boldsymbol{\sigma}^2\) of a diagonal Gaussian, and we sample \(\mathbf{z}=\boldsymbol{\mu}+\boldsymbol{\sigma}\odot\boldsymbol{\epsilon}\) with \(\boldsymbol{\epsilon}\sim\mathcal{N}(\mathbf{0},\mathbf{I})\).

The decoder projects the 32 latent channels to dimension 256, applies six transformer layers, and splits every latent vector into eight node queries. After adding learned slot embeddings, the queries attend to the processed latent set. Linear heads predict a three-dimensional position, a logarithmic radius, a 32-dimensional parent query and key, and a validity logit for every node slot.

The Perceiver prior network has 128 learned latent queries and four self-attention layers. A second set of 758 queries attends to these features, passes through two further self-attention layers, and predicts \(\widehat{\mathbf{z}}(\mathbf{P})\in\mathbb{R}^{758\times32}\). All attention blocks in Stage~1 use eight heads.

\subsection{Training Objective}
\label{ssec:appendix-stage1-objective}

With \(m_i\) the valid-node mask, the geometry terms are
\begin{equation}
\label{eq:stage1-geometry-losses}
\mathcal{L}_{\mathrm{pos}}=
\frac{1}{3\sum_i m_i}\sum_i m_i
\left\lVert\widehat{\mathbf{p}}_i-\mathbf{p}_i\right\rVert_2^2,
\qquad
\mathcal{L}_{\mathrm{rad}}=
\frac{1}{\sum_i m_i}\sum_i m_i
\left(\widehat{\ell}_i-\ell_i\right)^2,
\end{equation}
where \(\ell_i\) is the standardized logarithmic radius. We treat parent prediction as a classification over preceding nodes. The score of candidate \(j\) for child \(i\) is \(a_{ij}=\mathbf{q}_i^{\mathsf{T}}\mathbf{k}_j/\sqrt{32}\); we mask all candidates with \(j\geq i\) and all padding slots and compute the cross-entropy \(\mathcal{L}_{\mathrm{par}}\) against the true parent. The validity loss \(\mathcal{L}_{\mathrm{mask}}\) is a binary cross-entropy over all slots.

We regularize the posterior toward the conditioned prior prediction \(\mathcal{N}(\widehat{\mathbf{z}}(\mathbf{P}),\mathbf{I})\),
\begin{equation}
\label{eq:conditional-kl-loss}
\mathcal{L}_{\mathrm{KL}}=-\frac{1}{2}
\operatorname{mean}\!\left[
1+\log\boldsymbol{\sigma}^2-
\left(\boldsymbol{\mu}-\operatorname{sg}
[\widehat{\mathbf{z}}(\mathbf{P})]\right)^2-
\boldsymbol{\sigma}^2
\right],
\end{equation}
where \(\operatorname{sg}\) is the stop-gradient operator, and the Perceiver prior network is trained toward the posterior mean with
\(\mathcal{L}_{\mathrm{prior}}= \operatorname{mean}[(\widehat{\mathbf{z}}(\mathbf{P})- \operatorname{sg}[\boldsymbol{\mu}])^2]\). The two stop-gradients decouple encoder and prior updates. The loss weights are 1 (position), 0.5 (radius), 1 (parent), 0.5 (validity), 0.01 (KL), and 1 (prior); we anneal the KL weight linearly from 0 to 0.01 over the first 30 epochs.

\section{Stage~2: Conditional Flow Matching}
\label{sec:appendix-stage2}

\subsection{Architecture and Conditioning}
\label{ssec:appendix-stage2-architecture}

Stage 2 uses its own Perceiver point cloud encoder, separate from the Stage~1 Perceiver prior network. It maps 16-band Fourier features of 8,192 point coordinates to 256 latent features of dimension 384 through cross-attention and four self-attention layers. The DiT projects each tree latent vector to dimension 384 and adds a sinusoidal encoding of its position in the sequence. Its 12 blocks apply self-attention to these vectors, cross-attention to the point cloud features, and a feedforward network of dimension 1,536. Each branch uses Adaptive Layer Normalization Zero (AdaLN-Zero). We normalize both the point cloud features and their learned null replacements before cross-attention. A final linear layer maps the result back to the 32 latent channels and predicts the flow velocity. We use six attention heads and dropout 0.1 in the DiT.

The point cloud features form the key and value memory for cross-attention in every DiT block. From their mean, a separate head predicts a normalized node-count estimate
\(\widehat{N}/1000\), with regression target \(N/1000\), where \(N\) is the number of graph nodes. Here,  \(\widehat{N}\) denotes the corresponding node-count estimate before normalization, as in Fig.~\ref{fig:treeflow-stage2}. We project this estimate, detach its gradient for the DiT condition, and add it to the time embedding together with a learned species embedding. Before computing the sinusoidal time embedding, we multiply \(t\in[0,1]\) by 1,000. The count estimate informs the flow about tree size. It does not set the number of nodes the VAE decoder produces. For classifier-free guidance, we jointly replace the point cloud memory, count condition, and species embedding with learned null conditions for 10\% of training samples. The count head still receives the actual point cloud for its auxiliary loss.

We use no prior-mean offset, so the flow model predicts the full posterior mean. We rescale the cached posterior means by their inverse root-mean-square over the training set. The mean squared error of the count prediction defines \(\mathcal{L}_{N}\).

\subsection{Geometric Training Objective}
\label{ssec:appendix-stage2-geometric-objective}

For the canopy coverage loss described in Sec.~\ref{ssec:conditional-skeletal-graph-generation}, we sample four equally spaced points along every valid decoded edge. We derive the tolerance \(\tau=0.1974\) in standardized coordinates from the median edge length of the reference graphs in the joint training set. Each evaluation uses at most 2,048 canopy points and 4,096 edge samples from eight trees per batch. We apply the term only to samples with \(t>0.5\), activate it at epoch 30, and increase its weight linearly to one over the following 20 epochs. The count loss has a weight of one. The final configuration contains no additional height loss.
For Stage~2 variants with chain angle loss, we additionally penalize excessive turns along nonbranching paths. Let \(\mathcal{K}_b\) contain the valid nodes of tree \(b\) that have a parent and exactly one child, and let \(\pi(i)\) and \(c(i)\) denote their parent and child. For node positions \(\mathbf{Y}=(\mathbf{y}_i)_i\), we measure the turn between consecutive edges by
\begin{equation}
\label{eq:chain-turn}
\kappa_i(\mathbf{Y})=1-
\frac{(\mathbf{y}_i-\mathbf{y}_{\pi(i)})^{\mathsf T}
(\mathbf{y}_{c(i)}-\mathbf{y}_i)}
{\lVert\mathbf{y}_i-\mathbf{y}_{\pi(i)}\rVert_2
\lVert\mathbf{y}_{c(i)}-\mathbf{y}_i\rVert_2+\varepsilon},
\qquad \varepsilon=10^{-8}.
\end{equation}

We estimate the clean latent as \(\widehat{\mathbf{x}}_1=\mathbf{x}_t+(1-t)\mathbf{v}_{\theta}(\mathbf{x}_t,t\mid\mathbf{P},s)\) and obtain predicted node positions \(\widehat{\mathbf{Y}}\) from the frozen Stage~1 decoder. The graph topology and chain-node set come from the reference, not from the decoder's parent predictions. Using predicted and reference positions in the same standardized coordinate frame, the chain angle loss for a sampled sub-batch \(\mathcal{B}\) is

\begin{equation}
\label{eq:chain-angle-loss}
\mathcal{L}_{\mathrm{ang}}=
\frac{1}{|\mathcal{B}|}\sum_{b\in\mathcal{B}} t_b
\frac{1}{\max(1,|\mathcal{K}_b|)}
\sum_{i\in\mathcal{K}_b}
\left[\kappa_i(\widehat{\mathbf{Y}}_b)
-\kappa_i(\mathbf{Y}_b)\right]_+.
\end{equation}

Thus, the term penalizes a predicted turn only when it is sharper than the corresponding reference turn; it does not force genuinely curved reference paths to be straight. We evaluate it on eight randomly selected trees per training batch. When enabled, it enters the Stage~2 objective as \(\lambda_{\mathrm{ang}}\mathcal{L}_{\mathrm{ang}}\); the value of \(\lambda_{\mathrm{ang}}\) depends on the selected model variant.

\section{Optimization and Inference}
\label{ssec:appendix-treeflow-train-inference}

\subsection{Stage~1 Training}
\label{ssec:appendix-stage1-training}

We optimize with AdamW (weight decay 0.01), clip the gradient norm at 1.0, and follow 500 warm-up steps with a cosine learning-rate schedule. Training stops once the validation parent accuracy has not improved for 30 epochs. Both stages use random seed 12.

\subsection{Stage~2 Training}
\label{ssec:appendix-stage2-training}

We use AdamW with weight decay 0.01, clip the gradient norm at 1.0, and start a cosine schedule after 1,000 warm-up steps. Training stops after 40 epochs without validation improvement. We maintain an exponential moving average of the parameters with decay 0.999.
First, we train without the chain angle loss for at most 400 epochs and then continue from these weights for at most 200 epochs with a learning rate of \(10^{-4}\) with the chain angle loss.
During training, we select the checkpoint with the lowest sum of validation flow-matching loss and, if active, the weighted canopy coverage loss.
The fine-tuning stage uses 200 warm-up steps, applies the canopy coverage loss from its first epoch, and stops after 50 epochs without validation improvement.

\subsection{Flow Integration and Graph Repair}
\label{ssec:appendix-inference-repair}

We integrate the flow with Euler steps, \(\mathbf{x}^{(k+1)}=\mathbf{x}^{(k)}+\Delta t\, \mathbf{v}_{\theta}(\mathbf{x}^{(k)},t_k\mid\mathbf{P},s)\). The VAE decoder retains all slots with validity probability above 0.5, always retains the root, and assigns every remaining node to the preceding valid node with the highest parent score. To remove rare overlong edges, we cut every parent edge longer than twelve times the median edge length of the tree, except the edges that leave the root node. We reconnect each detached component with a single edge, from the node that lost its parent to the nearest node of the largest component, and a final preorder renumbering restores \(\pi(i)<i\). The trunk is a single edge from the ground to the first branching point, and in the birch references it measures nine median edge lengths. A lower threshold therefore severs it, turns the foot of the tree into a leaf, and roots the renumbered graph inside the crown. At twelve, the repair leaves 90 percent of the birch reference graphs unchanged and still removes the much longer incorrect pointers of the flow.

\section{TreesFormer Evaluation Details}
\label{app:treesformer}

\subsection{Released Data and Skeleton Decoding}
\label{ssec:treesformer-data}
The release contains trees from 13 species and provides a DSM point cloud, an orthophoto, a surface point cloud of the complete mesh, and an L-string for each tree. The L-string is the only skeletal representation and does not contain branch radii. Because the paper does not state the quantization settings, we inferred them from the released L-strings: 15 bins for length and 12 bins each for azimuth and elevation. The released checkpoint instead specifies 10 length bins, but indices above 9 account for only 0.01\,\% of all length tokens.

We decode the L-strings with the inferred bin counts and scale each skeleton to the height of its DSM point cloud. To obtain the radii required by our representation, we assign \(r=r_0g^{S-1}\) from the Strahler order \(S\), with \(r_0=5\,\mathrm{mm}\) and \(g=1.5\). We use the DSM point cloud without modification. It is formed by extruding the height map to the ground rather than by sampling the visible surface, so its interior points do not provide branch locations. We reserve 15\,\% of the released training set for model selection and do not use the test set during development.

For the reverse comparison, we convert our reference skeletons with the authors' tokenizer and the same quantization settings, without pruning the branch hierarchy.

\subsection{Model Adaptation and Inference}
\label{ssec:treesformer-training}
The released skeletons contain nodes with up to 14 children, for which our decoder reaches a parent accuracy of 0.990. We therefore use four rather than eight nodes per latent vector, set \(d_{\mathrm{model}}=384\), increase the parent query and key dimension to 64, and use eight encoder and eight decoder layers. This raises the parent accuracy to 0.995; Stage~2 is otherwise unchanged. The model also embeds the 13 species labels. Thus, our method receives a species label that TreesFormer does not use, whereas TreesFormer receives the orthophoto that our method does not use.
Stage~2 is trained from scratch on this dataset with the chain angle loss at \(\lambda_{\mathrm{ang}}=0.6\); we selected this weight on the validation split, where the value of \(2.0\) used on our own data proved too strong because the reference skeletons here are considerably straighter (median turn per node \(33.5^\circ\) against \(44.4^\circ\)), so the one-sided hinge is active far more often. At inference, we draw a single sample per tree for each method. We use a classifier-free guidance scale of 2.0 for our model and a sampling temperature of 1.0 for TreesFormer.
On the TreesFormer dataset, we report the authors' published results. For the qualitative reconstructions shown in Fig.~\ref{fig:comparison-treesformer}, we use the publicly available checkpoint and data, and scale each predicted skeleton to the height of its DSM point cloud, as for the reference skeletons. This combination yields a Chamfer distance of 0.22 under the node-based metric, compared with 0.19 reported by the authors. We note a difference in length quantization between the checkpoint and the provided L-strings, which may explain the deviation from the published results.
When reproducing TreesFormer on our data, we use the authors' inference script with temperature 1.0 and a maximum of 1,024 tokens. We leave three differences between the released implementation and the paper unchanged: the implemented loss weights differ from the published values, the Chamfer term operates on the L-string states rather than on the point cloud, and the released code does not contain the described token-budget simplification.

\subsection{Evaluation Protocol}
\label{app:treesformer-metrics}
We evaluate both methods on a single generated skeleton per tree. For the node-based ablation metric, we follow the released evaluation code. It normalizes the prediction and reference to the reference bounding box, samples 1,024 nodes from each, sums the two directed mean nearest-neighbor distances for the Chamfer distance, and evaluates coverage and precision with a threshold of 0.10 times the box size.

The code for the comparison with prior work was not released. We therefore implement the protocol described, using the complete-mesh surface cloud as the reference, sampling 2,048 points from each representation, applying a threshold of 5\,\% of the bounding box, and sampling skeleton edges every 2~cm. On our dataset, the reference skeleton is the true skeleton sampled at the same interval.
For the cloud coverage and spill metrics defined in Sec.~\ref{sec:treesformer}, we set \(\tau\) to the median edge length of the reference skeletons.

\section{AdTree Evaluation Details}
\label{app:adtree}

\subsection{Model Adaptation for Complete Point Clouds}
\label{ssec:adtree-adapted-model}

The autoencoder for complete point clouds uses \(M=1{,}536\) farthest-point anchors with \(C=8\) node slots per anchor and a 32-dimensional latent vector for each anchor. A graph node is assigned to the nearest anchor with a free slot among its 16 nearest anchors.
Each latent vector encodes the 32 nearest cloud points, and parent prediction considers the slots of the 96 nearest candidate anchors.
Stage~2 predicts the complete sequence of 1,536 anchored latent vectors directly and therefore does not use a separate Perceiver point cloud encoder or node-count head.
Instead, we use the chain angle loss for Stage 2 with \(\lambda_{\mathrm{ang}}=2\), and all complete point cloud results use the checkpoint from epoch 620.
As for the top-down model, graph repair turns the decoded parent pointers into a single rooted tree and cuts parent edges longer than twelve times the tree's median edge length (Sec.~\ref{ssec:appendix-inference-repair}). We apply no further post-processing such as smoothing.

\subsection{Data and Evaluation Sets}
\label{ssec:adtree-data}

The dense complete point clouds contain 290,000 to 830,000 points per tree, sampled from the branch surfaces without foliage. The reference is the simplified skeleton with a radius at both ends of each segment. We provide \name\ with a deterministic sample of 32,768 points and evaluate AdTree both on this sample and on the dense input. AdTree internally removes points separated by less than 0.1\,\% of the bounding-box diagonal, approximately 2~cm for these trees. This retains 24,000 to 31,000 points from a 32,768-point sample and approximately 190,000 points from a dense input.

For the top-down setting, we use the 8,192-point canopy point clouds from the main evaluation. AdTree expects the \(z\) axis to point upward, so we rotate the inputs from our \(y\)-up frame and transform the reconstructions back before evaluation. The complete point cloud evaluation contains all retained validation trees of maple, oak, and pine, comprising 404 maple, 412 oak, and 400 pine trees, respectively.

\subsection{AdTree Output Processing}
\label{ssec:adtree-processing}

We use the released command-line reconstruction with its default parameters. AdTree writes a smoothed skeleton with one radius per node and duplicates branching nodes once for every incident smoothed path. For topology metrics only, we merge nodes with identical coordinates before counting branches. This removes representational duplicates without altering the reconstructed geometry.

\subsection{Evaluation Metrics}
\label{app:adtree-metrics}

We evaluate reconstruction accuracy against the same geometric primitive for all methods. We represent each branch as a frustum with a linearly interpolated radius. We sample its axis every 2~cm, use the six nearest axis samples to identify candidate segments for each cloud point, and retain the smallest surface distance \(\lvert d-r\rvert\), where \(d\) is the exact point-to-axis distance and \(r\) is the interpolated radius at the closest point. This avoids differences caused solely by mesh tessellation.

For the skeleton metrics, we sample both the prediction and the unthinned reference every 2~cm along their edges. The branching score uses nodes with at least two children. We greedily match prediction and reference nodes one-to-one in increasing order of distance, accept pairs within 25~cm, and compute \(F_1\) from the resulting precision and recall. The height error is the absolute difference between the vertical extents of the two skeletons.

\subsection{Additional Results}
\label{app:adtree-additional}

Table~\ref{tab:adtree-species} provides the species-specific complete point cloud results omitted from Table~\ref{tab:adtree}. In addition to the common 32,768-point setting, it reports AdTree with the dense input.

\begin{table}[t]
\centering
\caption{Complete point cloud results per species, reported as medians over all validation trees of the respective species. We report reconstruction accuracy in cm, Chamfer distance and height error \(\Delta H\) in m, the \(F_1\) score within 25~cm, and the \(F_1\) score of matched branching nodes (Br.).}
\label{tab:adtree-species}
\small
\setlength{\tabcolsep}{4pt}
\scalebox{0.9}{
\begin{tabular}{lccccc}
\hline
 & Rec.\ acc.\(\downarrow\) & Chamfer\(\downarrow\) & \(F_1\)@25\(\uparrow\) & \(\Delta H\downarrow\) & Br.\ \(F_1\uparrow\) \\
\hline
\multicolumn{6}{l}{\emph{Maple, 404 trees}} \\
Reference skeleton & 6.82 & 0.000 & 1.000 & 0.00 & 1.000 \\
AdTree, 32,768 points & 1.16 & 0.093 & 0.940 & 0.33 & 0.073 \\
AdTree, dense input & \textbf{1.12} & \textbf{0.066} & \textbf{0.990} & \textbf{0.10} & 0.018 \\
\name & 8.16 & 0.086 & 0.947 & 0.18 & \textbf{0.568} \\
\hline
\multicolumn{6}{l}{\emph{Oak, 412 trees}} \\
Reference skeleton & 4.77 & 0.000 & 1.000 & 0.00 & 1.000 \\
AdTree, 32,768 points & 5.88 & 0.073 & 0.964 & 0.20 & 0.132 \\
AdTree, dense input & \textbf{5.66} & 0.061 & 0.981 & 0.08 & 0.022 \\
\name & 5.72 & \textbf{0.041} & \textbf{0.993} & \textbf{0.07} & \textbf{0.789} \\
\hline
\multicolumn{6}{l}{\emph{Pine, 400 trees}} \\
Reference skeleton & 3.62 & 0.000 & 1.000 & 0.00 & 1.000 \\
AdTree, 32,768 points & 10.82 & 0.075 & 0.966 & 0.10 & 0.144 \\
AdTree, dense input & 10.54 & 0.071 & 0.970 & 0.07 & 0.043 \\
\name & \textbf{4.14} & \textbf{0.031} & \textbf{1.000} & \textbf{0.03} & \textbf{0.887} \\
\hline
\end{tabular}
}
\end{table}

The species dependence has different causes. On maple, AdTree places nodes directly on local surface samples and connects clusters of twig points, which benefits reconstruction accuracy without recovering the reference topology. On oak, its spanning tree follows one side of thick limbs because it centers only on the trunk. On pine, the simplification step removes small subtrees associated with needle clusters, and overestimated branch radii further increase the point-to-surface distance.

On the top-down clouds, the Chamfer distances per species for AdTree and \name\ are 0.494 and 0.497~m on birch, 0.600 and 0.448~m on maple, 0.460 and 0.473~m on oak, 0.692 and 0.194~m on pine, and 0.625 and 0.218~m on poplar. \name\ is closer on 18, 24, 16, 30, and 30 of the 30 trees per species, respectively.

\begin{figure}[t]
\centering
\includegraphics[width=\columnwidth]{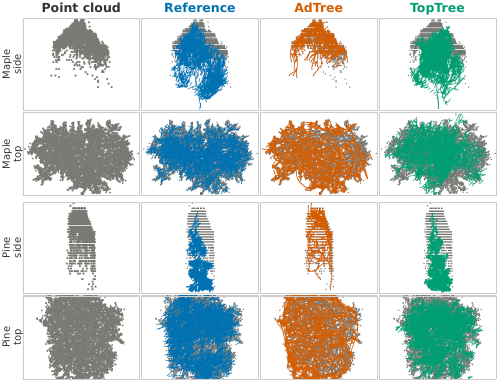}
\caption{Reconstruction from a top-down point cloud (gray, canopy from 80~m) for a maple and a pine. AdTree traces the leaf surface, whereas \name\ infers the skeleton beneath it.}
\label{fig:adtree-topdown}
\Description{Reconstructions by AdTree and TopTree from top-down point clouds of a maple and a pine.}
\end{figure}

\section{Comparison to TreeStructor}
\label{app:treestructor}

TreeStructor takes a forest point cloud, splits it into the point clouds of the single trees and then into the point clouds of their parts, retrieves a pre-generated branch part for each of them from a library by neural ranking over a learned embedding, and connects the retrieved parts into one surface mesh per tree.
We compare the two methods as surfaces against the reference branch mesh, rather than using the skeleton metrics in Sec.~\ref{app:adtree-metrics}.
In addition to surface distance, we report four quantities commonly measured on a reconstructed tree: height, diameter at breast height (DBH), crown width, and wood volume.

\subsection{Trees, Inputs and Surfaces}
\label{ssec:treestructor-data}

We compare the methods on nine validation trees: three each of maple, oak, and pine. The authors of TreeStructor ran their method on the dense point clouds of these trees, which contain 290,000 to 830,000 points. For \name, we use the complete-cloud model described in Sec.~\ref{ssec:adtree-adapted-model}, with a chain angle loss weight of 2 and the checkpoint from epoch 620. We provide this model with the 32,768-point samples described in Sec.~\ref{ssec:adtree-data}, while TreeStructor receives the dense clouds containing approximately 9 to 25 times as many points.
TreeStructor retrieves its parts from the pre-computed branch parts provided by its authors, which cover ten species including maple, oak, and pine.
For pine, the angle threshold for connecting branch parts is raised from 45 to 75 degrees to better reconstruct its wider branching angles.

TreeStructor directly produces a triangle mesh, whereas \name\ predicts a skeleton. To compare their outputs as surfaces, we convert both the predicted and reference skeletons into meshes using the mesh generator in our framework. This gives \name\ and the reference a consistent construction of branch surfaces, while TreeStructor uses its own mesh representation.

We evaluate only the woody structure and therefore remove foliage from all meshes, leaving the remaining geometry unchanged. We identify foliage faces by their object or material names. These faces account for 55 to 63\,\% of the reference and \name\ meshes and 12 to 18\,\% of the TreeStructor meshes. After removal, the reference meshes contain 3,400 to 25,000 branch faces, compared with 164,000 to 541,000 for TreeStructor.

Finally, we place all meshes in a common coordinate convention. We rotate each mesh so that its up axis aligns with \(+z\), place its lowest point at \(z=0\), and center it in \(xy\) using the vertices within the lowest 2\,\% of its height. We apply no further registration, so any remaining systematic displacement contributes to the measured error.

\subsection{Metrics}
\label{ssec:treestructor-metrics}

We evaluate surface agreement by sampling 100,000 points from each mesh uniformly by surface area and computing the symmetric Chamfer distance.
Sampling by surface area avoids bias from vertex densities, which differ by two orders of magnitude between the reference and reconstructed meshes.
To account for differences in tree size, we also report the normalized Chamfer
distance \(\mathrm{NCD}\). For this surface comparison, we define it as CD divided by the diagonal of the reference bounding box.

In addition to surface agreement, we measure tree height, diameter at breast height (DBH), crown width, and volume on the meshes after foliage removal.
We define height as the mesh's vertical extent.
To estimate DBH, we intersect the mesh with horizontal planes at five heights between 1.2 and 1.4~m, fit a circle to each resulting outline by least squares, and report the median diameter of the accepted outlines.
We exclude outlines whose widest span exceeds 1.6 times their equivalent diameter to reduce the influence of cross-sections that intersect multiple branches rather than a single trunk.

For crown width, we project the mesh vertices onto the ground plane and compute their convex hull.
We then average the maximum and minimum Feret widths to obtain a measure independent of the tree's orientation around the vertical axis.
To estimate volume, we cap open boundary loops, voxelize each mesh with a voxel size equal to its longest axis extent divided by 400, and fill the interior.
We apply this procedure to all meshes and count regions where branch tubes overlap only once.

\subsection{Results}

We report median results for each species and across all nine trees in Table~\ref{tab:treestructor}.
\name\ achieves a lower Chamfer distance on every tree, with an overall median of 3.1~cm compared with 12.8~cm for TreeStructor (Table~\ref{tab:treestructor-trees}).
The methods use different input resolutions, with TreeStructor receiving dense point clouds and \name\ receiving 32,768-point samples.

\begin{figure}[t]
\centering
\includegraphics[width=\columnwidth]{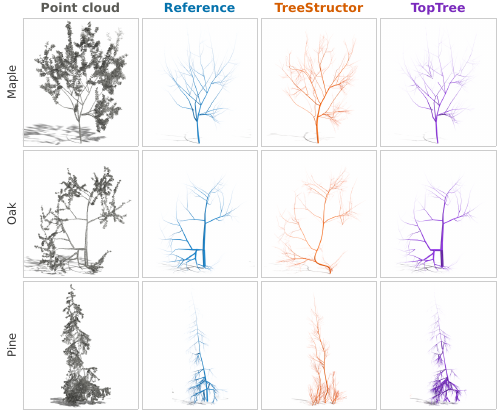}
\caption{Reconstructions from complete point clouds for maple 8181, oak 5921, and pine 1221.
We render the branch surfaces after foliage removal and display the trees at the same size.
TreeStructor reconstructs the trunks and main branches, with narrower crowns than the reference in these examples.
For pine, its segmentation step identifies ten separate trees within the input cloud, which it then reconstructs individually.
The \name\ reconstructions more closely follow the reference branching structure.}
\label{fig:treestructor}
\Description{Reconstructed branch surfaces from complete point clouds of a maple, an oak, and a pine.}
\end{figure}

TreeStructor segments each cloud before reconstruction, identifying multiple trees within some individual reference trees, up to ten for pine.
The authors attribute this behavior to the height-based localization, which targets forest data where low branches are uncommon.
Some trees in our dataset have branches below the expected root height, which the segmentation identifies as separate trees.
Fig.~\ref{fig:treestructor} illustrates this for pine.
We evaluate all returned trees together as the reconstruction of each input cloud.

TreeStructor reconstructs the trunks and main branches, but its reconstructions span a narrower height range (7.73 to 8.17~m) than the references (7.63 to 9.42~m).
Its crowns are also narrower than the reference in eight of nine cases.
Median absolute relative errors are 7.0\,\% for height and 11.2\,\% for crown width, with the largest species-level errors occurring for pine.

For wood volume, \name\ achieves an overall median error of 9.6\,\%, compared with 32.3\,\% for TreeStructor.
However, TreeStructor estimates pine volume more accurately, with a median error of 15.5\,\% compared with 44.4\,\%.
For DBH, we exclude one oak tree because a fork below breast height prevents a valid reference circle fit.
Across the remaining trees, median errors are 7.8\,\% for \name\ and 27.3\,\% for TreeStructor.

The small sample and different input resolutions limit the conclusions of this comparison.
The shared mesh generator for \name\ and the reference may also influence surface agreement.
Within this sample, \name\ achieves lower Chamfer distances on all nine trees and lower median errors for every species and metric except pine wood volume.

\begin{table}[t]
\centering
\caption{Surface comparison on nine trees, three per species, as medians over the trees of a block.
CD is the Chamfer distance to the reference branch surface, and NCD is the same value relative to its bounding-box diagonal. The \(\varepsilon\) columns are absolute relative errors of height, crown width, wood volume, and DBH. \(\varepsilon_{\mathrm{DBH}}\) leaves out oak\_5921, whose reference forks below breast height and offers no trunk to measure.}
\label{tab:treestructor}
\scalebox{0.79}{
\begin{tabular}{lcccccc}
\hline
 & CD [cm] & NCD [\%] & \(\varepsilon_H\) [\%] & \(\varepsilon_W\) [\%] & \(\varepsilon_V\) [\%] & \(\varepsilon_{\mathrm{DBH}}\) [\%] \\
\hline
\multicolumn{7}{l}{\emph{TreeStructor}} \\
\quad Maple & 12.84 & 1.03 & 6.36 & 8.74 & 109.8 & 8.0 \\
\quad Oak & 27.93 & 2.35 & 3.49 & 3.00 & 13.0 & 74.3 \\
\quad Pine & 10.47 & 1.03 & 12.53 & 15.01 & \textbf{15.5} & 26.9 \\
\quad All & 12.84 & 1.03 & 6.95 & 11.21 & 32.3 & 27.3 \\
\hline
\multicolumn{7}{l}{\emph{\name}} \\
\quad Maple & \textbf{2.77} & \textbf{0.21} & \textbf{0.15} & \textbf{0.49} & \textbf{1.2} & \textbf{7.3} \\
\quad Oak & \textbf{7.39} & \textbf{0.62} & \textbf{0.34} & \textbf{0.39} & \textbf{8.3} & \textbf{7.4} \\
\quad Pine & \textbf{4.05} & \textbf{0.38} & \textbf{0.29} & \textbf{0.59} & 44.4 & \textbf{8.3} \\
\quad All & \textbf{3.11} & \textbf{0.30} & \textbf{0.29} & \textbf{0.45} & \textbf{9.6} & \textbf{7.8} \\
\hline
\end{tabular}
}
\end{table}

\begin{table}[t]
\centering
\caption{Symmetric Chamfer distance to the reference branch surface for each tree, in cm.
The columns list the three maple trees, followed by the three oak and three pine trees.
Bold values indicate the lower distance for each tree.}
\label{tab:treestructor-trees}
\scalebox{0.65}{
\begin{tabular}{lccccccccc}
\hline
Sample\# & 321 & 541 & 8181 & 4461 & 5921 & 7961 & 1061 & 1221 & 3441 \\
\hline
TreeStructor & 19.8 & 4.8 & 12.8 & 10.5 & 27.9 & 45.0 & 13.6 & 10.5 & 10.3 \\
\name & \textbf{2.7} & \textbf{2.8} & \textbf{2.9} & \textbf{1.4} & \textbf{7.4} & \textbf{14.0} & \textbf{4.1} & \textbf{4.3} & \textbf{3.1} \\
\hline
\end{tabular}
}
\end{table}

\section{Sample Diversity}
\label{app:sample-diversity}

We evaluate whether \name\ generates different skeletons for the same point cloud while still following its shape.
For that, we use the five-species top-down model from the coverage evaluation in Table~\ref{tab:coverage} and generate five samples for each validation tree.
Only the initial noise seed changes between samples.
We keep the number of Euler steps (50), the guidance scale (2), and the graph repair procedure (Sec.~\ref{ssec:appendix-inference-repair}) fixed. We use all 1,634 validation trees (108 birch, 399 maple, 403 oak, 368 pine, and 356 poplar).

To assess how closely each sample follows the point cloud, we use the coverage and spill metrics defined in Sec.~\ref{sec:treesformer}, with \(\tau\) set to the median reference edge length of each species (0.27 to 0.51~m).
For each tree, we compute the standard deviation of both metrics across its five samples.
We then quantify geometric variation through the height range \(\Delta H\) and the symmetric Chamfer distance between every pair of samples, denoted by \(\mathrm{CD}_{ss}\).
We also compute the distance from each sample to the reference, \(\mathrm{CD}_{sr}\), to put the variation between samples into context.
Both distances use points sampled along the skeleton edges in 3D.

Table~\ref{tab:sample-diversity} reports mean coverage and spill, together with median variability and distance measures, per species and across all 1,634 validation trees.
Coverage and spill vary little across samples, while the skeleton geometry changes.
The median height range is 0.68~m, and the median distance between samples is 0.31~m, compared with 0.35~m between samples and references.
The median per-tree ratio of these distances is 0.93.
Thus, samples from the same point cloud differ from one another almost as much as they do from the reference, while retaining similar coverage and spill.

\begin{figure*}[t]
\centering
\includegraphics[width=\textwidth]{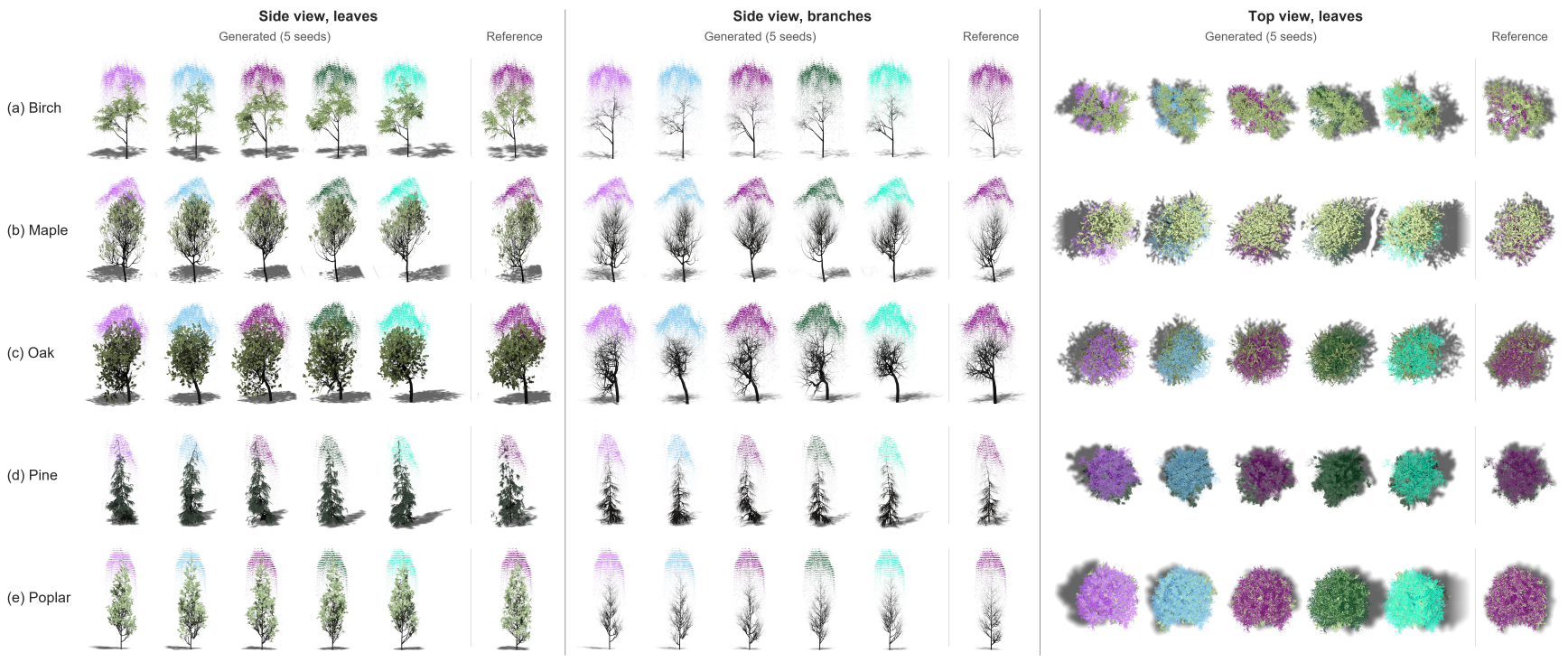}
\caption{Five samples of \name\ for the same top-down point cloud and the reference, one validation tree per species.
From left to right: side view with leaves, side view of the branches, and top view with leaves.
The input cloud is shown in a different color for each sample.}
\label{fig:sample-diversity}
\Description{Five generated samples and the reference for one validation tree per species.}
\end{figure*}

These differences mainly concern the arrangement of branches within the crown.
The node count remains nearly constant, with a median coefficient of variation of 0.73\,\%, because the flow is conditioned on the node count predicted from the point cloud (Sec.~\ref{ssec:appendix-stage2-architecture}).
Fig.~\ref{fig:sample-diversity} shows five samples and the reference for one validation tree per species.
We selected examples with high coverage and low spill across all five samples.

\begin{table}[t]
\centering
\caption{Five samples per input cloud on all 1,634 validation trees. Coverage and spill are means over the trees and samples of each species, as in Table~\ref{tab:coverage}.
\(\sigma\) is the standard deviation over the five samples of a tree, reported in percentage points (pp), and \(\Delta H\) is the range of their heights. These and the distances are medians over the trees of each species.
\(\mathrm{CD}_{ss}\) is the Chamfer distance between two samples of the same cloud, and \(\mathrm{CD}_{sr}\)
between a sample and the reference.
Coverage and spill are computed in the ground plane with \(\tau\) set to the median reference edge length of each species.}
\label{tab:sample-diversity}
\scalebox{0.63}{
\begin{tabular}{lcccccccc}
\hline
 & Cov. [\%] & \(\sigma_{\mathrm{Cov}}\) [pp] & Spill [\%] & \(\sigma_{\mathrm{Spill}}\) [pp] & \(\Delta H\) [m]
 & \(\mathrm{CD}_{ss}\) [m] & \(\mathrm{CD}_{sr}\) [m] & \(\mathrm{CD}_{ss}/\mathrm{CD}_{sr}\) \\
\hline
Poplar & 99.0 & 0.59 & 0.3 & 0.17 & 0.32 & 0.22 & 0.22 & 1.00 \\
Pine   & 98.0 & 0.96 & 0.6 & 0.36 & 0.65 & 0.19 & 0.21 & 0.91 \\
Oak    & 95.4 & 1.30 & 5.7 & 1.31 & 0.94 & 0.43 & 0.48 & 0.92 \\
Maple  & 97.5 & 1.21 & 2.6 & 0.84 & 0.86 & 0.38 & 0.43 & 0.90 \\
Birch  & 92.3 & 2.61 & 8.7 & 2.62 & 0.62 & 0.42 & 0.47 & 0.90 \\
\hline
All    & 97.1 & 1.03 & 2.8 & 0.66 & 0.68 & 0.31 & 0.35 & 0.93 \\
\hline
\end{tabular}
}
\end{table}

\end{document}